# Wavelet-Domain Multi-Scale Enhancement and Spectral Regularization for Semi-Supervised Ultrasound Image Segmentation

Xinwei Zhang[1], Junyu Wu[1], Chunyi Yue[2], Jax Luo[3], Xiangyu Meng[4], Guoping Xu[1,4*]

[1]School of Computer Science and Engineering, Hubei Key Laboratory of Intelligent Robot, Wuhan Institute of Technology, Wuhan, 430205, Hubei, China

[2]School of Information and Communication Engineering, Hainan University, Haikou, 570228, Hainan, China

[3]Neurological Institute, Cleveland Clinic, Cleveland, OH, 44195, USA

[4]Key Laboratory of Symbolic Computation and Knowledge Engineering of Ministry of Education, Jilin University, Changchun, 130012, Jilin, China

[*] Corresponding author: xugp@wit.edu.cn

## Abstract

**Background and Objective:** Ultrasound image segmentation plays an important role in computer-aided diagnosis owing to the non-invasive, cost-effective, and real-time nature of ultrasound imaging. However, accurate automatic segmentation remains challenging due to substantial scale variations, ambiguous boundaries, acoustic speckle noise, and limited pixel-level annotations. To address these challenges, this study aims to develop a frequency-decoupled semi-supervised ultrasound segmentation framework that improves cross-scale feature representation and model generalization under scarce annotations.

**Methods:** We propose WMSR (Wavelet Multi-Scale Enhancement and Spectral Regularization) within a teacher–student weak-to-strong consistency framework built upon a frozen pretrained Vision Transformer encoder and a Dense Prediction Transformer decoder. Specifically, a Wavelet Low-Frequency Multi-Scale (WLMS) module is embedded across multiple encoding stages to perform multi-receptive-field residual aggregation exclusively within the two-dimensional discrete wavelet transform (2D-DWT) low-frequency approximation sub-band while passing high-frequency detail sub-bands through an unmodified bypass. Furthermore, 2D Spectral Wavelet Dropout (SWD) is introduced at the encoder–decoder bottleneck during training to stochastically mask directional high-frequency sub-bands while retaining low-frequency structure, regularizing feature learning against speckle noise.

**Results:** Extensive experiments on three public ultrasound benchmarks—BUS-BRA (breast lesions), TN3K (thyroid nodules), and CCAUI (common carotid artery)—demonstrate that WMSR consistently outperforms eight competing semi-supervised baselines under both 1% and 5% labeled regimes. Specifically, WMSR achieves Dice similarity coefficient (Dice) and 95th percentile Hausdorff distance (HD95, in pixels) scores of 90.53%/15.11 (1%) and 90.90%/21.22 (5%) on BUS-BRA, 81.99%/57.10 (1%) and 83.55%/50.58 (5%) on TN3K, and 95.14%/7.80 (1%) and 95.61%/7.35 (5%) on CCAUI, while attaining superior zero-shot cross-organ generalization (67.07% Dice and 89.31 HD95 from BUS-BRA to TN3K). Ablation studies further confirm the complementary roles of WLMS and SWD.

**Conclusions:** Integrating wavelet-domain low-frequency multi-scale enhancement with high-frequency spectral regularization substantially improves structural completeness and boundary precision in semi-supervised ultrasound segmentation under scarce labels. Our code will be available at https://github.com/xwdevai/WMSR.

# 1. Introduction

Medical image segmentation constitutes a fundamental cornerstone for organ morphometry, lesion assessment, and computer-aided diagnosis and treatment [1]. Ultrasound imaging is widely used in clinical screening due to its real-time performance, accessibility, and non-ionizing nature [2]. Nevertheless, inherent limitations including substantial scale variations, ambiguous boundaries and low signal-to-noise ratios pose substantial challenges for accurate segmentation [3]. As shown in Fig. 1, clinical targets including breast lesions, thyroid nodules, and the common carotid artery vary widely in spatial scale and often present indistinct boundaries under low contrast. Accurate ultrasound segmentation therefore demands models that capture multi-scale regional context while incorporating principled regularization to suppress high-frequency speckle noise, without blurring anatomical boundaries.

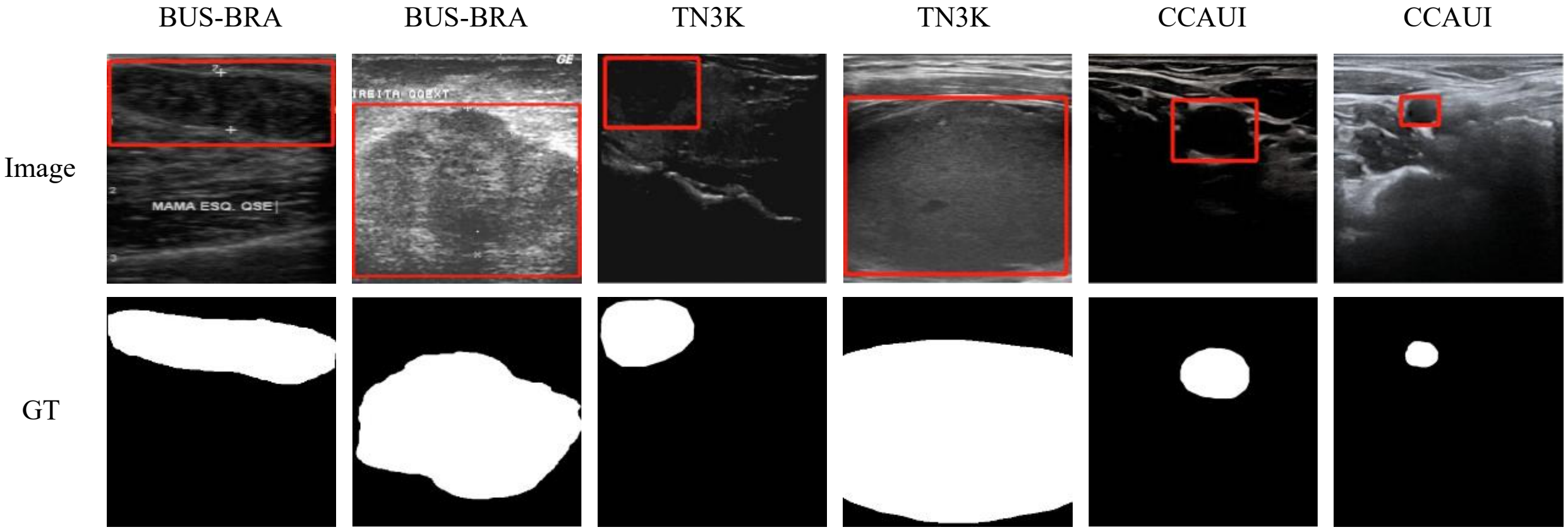

**Fig. 1.** Representative ultrasound images from the BUS-BRA, TN3K, and CCAUI datasets (with red boxes highlighting the target regions) alongside their corresponding manually annotated ground-truth (GT) masks. These samples highlight two key challenges in ultrasound segmentation: pronounced variations in target scale and complex local speckle textures around indistinct target boundaries.

Convolutional encoder–decoder networks, exemplified by U-Net and its variants, have significantly advanced the field of medical image segmentation [4–6]. Nevertheless, the fully supervised paradigm relies heavily on meticulous, pixel-level annotations provided by clinical experts, which entails an extremely high labeling cost [7]. Semi-supervised medical image segmentation, which facilitates collaborative learning by leveraging a small set of labeled data alongside a large volume of unlabeled images, has emerged as a vital strategy for addressing annotation scarcity and enhancing model generalization in ultrasound imaging [2, 8].

Existing semi-supervised segmentation (SSS) methods primarily rely on pseudo-label generation and consistency regularization to derive supervisory signals from unlabeled data [9–12]. More recently, combining self-supervised Vision Transformer (ViT) representations [13] with weak-to-strong consistency and feature-level perturbation has demonstrated strong potential under low-annotation regimes [14]. However, adapting this paradigm to ultrasound segmentation exposes two critical limitations centered on multi-scale representation and regularization constraints. First, ultrasound targets exhibit substantial spatial-scale variations, while their local textures are often entangled with speckle noise. Conventional encoders, however, generally lack explicit frequency-aware mechanisms for local multi-scale feature aggregation, limiting their ability to capture discriminative cross-scale structures [15]. Second, existing feature-level stochastic perturbations for consistency regularization are typically applied in the spatial or feature domain without explicitly controlling frequency-specific responses, whereas recent ultrasound studies highlight the importance of explicit frequency-band manipulation for suppressing speckle and preserving boundaries [16]. Consequently, conventional spatial perturbations may insufficiently suppress the model's dependence on noise-sensitive high-frequency components while maintaining the integrity of low-frequency structural information.

For multi-scale representation, convolutional neural networks (CNNs) commonly employ multi-branch architectures, such as Inception-style blocks and Atrous Spatial Pyramid Pooling (ASPP) [17–19], or hierarchical feature fusion mechanisms, such as Feature Pyramid Networks (FPN) [20], to accommodate variations in object scale through receptive-field diversity and cross-level feature aggregation. Despite their effectiveness in capturing multi-scale spatial information, these approaches generally process low-frequency structural variations and high-frequency details within the same spatial representation, without explicitly distinguishing contextual aggregation from fine-detail preservation. This limitation is particularly relevant to ultrasound imaging, where structural information is often intertwined with high-frequency speckle patterns. In contrast, conventional Vision Transformer (ViT) encoders maintain a fixed token-grid resolution across transformer layers, lacking the hierarchical spatial representations naturally provided by multi-stage CNN architectures [21]. Consequently, incorporating local multi-scale inductive biases into ViT-based models remains important for dense prediction tasks [22]. Although architectures such as the Dense Prediction Transformer (DPT) partially address this issue by reassembling multi-depth encoder representations into multi-resolution feature maps during decoding [23], frequency-selective local multi-scale modeling within the encoder hierarchy remains relatively underexplored.

To mitigate this limitation in multi-scale modeling, we propose the Wavelet Low-Frequency Multi-Scale (WLMS) module and embed it at multiple encoding stages of a ViT encoder. Using the 2D Discrete Wavelet Transform (DWT) to separate spatially slowly-varying low-frequency approximations from directional high-frequency details [24], the WLMS module restricts multi-scale context aggregation solely to the downsampled low-frequency approximation sub-bands. Specifically, four parallel convolutional branches with different kernel sizes and dilation rates implement multi-receptive-field feature extraction, followed by element-wise mean fusion and residual enhancement. The refined low-frequency representation is subsequently reconstructed with the original intact high-frequency sub-bands through the Inverse Discrete Wavelet Transform (IDWT). By decoupling frequency pathways during multi-scale aggregation, WLMS progressively enriches cross-scale regional context along the encoding hierarchy while retaining high-frequency information critical for preserving boundary details.

To address the limitations of conventional feature-level regularization, stochastic feature perturbations such as element-wise Dropout and spatial channel dropout mitigate feature co-adaptation by randomly masking activations during training [25, 26]. In dual-view weak-to-strong consistency frameworks, spatially complementary channel masking is commonly used as a feature-level regularization constraint to enforce prediction consistency across complementary channel subsets [14]. Nevertheless, zeroing out entire channels in the spatial domain eliminates both low-frequency structural contours and high-frequency speckle textures simultaneously. Such an operation lacks sufficient granularity to regulate high-frequency noise independently of macroscopic lesion shapes [27]. To impose frequency-selective regularization prior to dense feature learning, we present 2D Spectral Wavelet Dropout (SWD) for multi-stage encoded representations during consistency training. SWD preserves the low-frequency approximation sub-bands intact and randomly masks directional high-frequency detail sub-bands with unbiased scaling.

Building upon these two complementary mechanisms, we propose WMSR (Wavelet Multi-Scale Enhancement and Spectral Regularization), a semi-supervised framework for ultrasound image segmentation that integrates WLMS and SWD into a weak-to-strong consistency learning paradigm. Specifically, WLMS enhances multi-scale contextual representations through low-frequency feature aggregation, whereas SWD introduces frequency-selective stochastic regularization by perturbing high-frequency detail sub-bands. Collectively, they establish a frequency-decoupled learning strategy that improves contextual representation while promoting robustness to high-frequency interference under limited supervision. The main contributions of this work are summarized as follows:

(1) We propose the WMSR semi-supervised ultrasound segmentation framework, which incorporates a Wavelet Low-Frequency Multi-Scale (WLMS) enhancement module. This module conducts multi-receptive-field residual aggregation on downsampled low-frequency sub-bands across multiple encoding stages, while retaining high-frequency details through an unmodified bypass path.

(2) We introduce 2D Spectral Wavelet Dropout (SWD) as a frequency-selective spectral regularization constraint between feature encoding and dense decoding. It randomly masks high-frequency detail sub-bands during training to mitigate overfitting to ultrasound speckle and stabilize low-frequency structural representations.

(3) We systematically validate the proposed WMSR framework through comparative and ablation studies on three public ultrasound segmentation benchmarks: BUS-BRA [28] (breast lesions), TN3K [29] (thyroid nodules), and CCAUI [30] (common carotid artery). The results demonstrate the synergistic efficacy of wavelet-domain multi-scale enhancement and spectral regularization under scarce annotations.

# 2. Related Work

## 2.1 Semi-Supervised Medical Image Segmentation

Semi-supervised medical image segmentation aims to leverage unlabeled images effectively when human-annotated data is limited. Within the teacher–student consistency framework, Mean Teacher [9] updates the teacher model using an exponential moving average (EMA) of the student network's weights to generate consistency targets. To address ambiguous regions in medical images, UA-MT [10] employs Monte Carlo-based stochastic forward passes to estimate uncertainty, filtering out unreliable supervision from high-entropy (high-uncertainty) areas. DTC [31] incorporates shape-topology constraints by establishing a dual-task consistency between pixel-wise segmentation and geometric level sets. CPS [32] utilizes cross-pseudo-supervision between two networks to foster diversified learning. URPC [33] and MC-Net+ [34] leverage pyramid-based multi-scale outputs and multi-decoder mutual consistency, respectively, to quantify uncertainty and constrain prediction discrepancies. CoraNet [35] further introduces an inconsistency-aware uncertainty estimation strategy to mitigate the accumulation of erroneous pseudo-labels.

Beyond the aforementioned model-based consistency, weak-to-strong data-driven consistency learning seeks to better exploit unlabeled samples by applying amplified perturbations in both the input and feature spaces. FixMatch [11] uses high-confidence predictions from weakly augmented views to supervise strongly augmented views. ICT [36] encourages decision boundaries to fall into low-density regions through linear interpolation of unlabeled samples and their corresponding predictions. UniMatch [37] builds upon dual strong-augmentation branches by introducing an auxiliary feature-perturbation stream to expand the consistency space; subsequent research has further integrated large-scale self-supervised visual backbones with channel-wise complementary masking strategies to strengthen representation constraints between strongly augmented views [14]. FreeMatch [38] proposes an adaptive confidence threshold adjustment mechanism to improve the utility of pseudo-labels, particularly during the early stages of training or in scenarios involving class imbalance. Furthermore, data-mixing strategies tailored for medical imaging scenarios have also seen significant progress. Inspired by the CutMix region-replacement strategy [39], BCP [12] performs bidirectional copy–paste between labeled and unlabeled samples to alleviate distribution shifts. ABD [40], in turn, adaptively schedules patch displacements according to pixel-level confidence to stabilize consistency training under strong perturbations. Through consistency constraints, pseudo-label optimization, and multi-view perturbation, these SSS strategies effectively exploit unlabeled data. Nevertheless, most existing methods apply perturbations only in the spatial domain and do not explicitly separate low-frequency anatomical structures from high-frequency ultrasound speckle, which motivates the frequency-decoupled design of WMSR.

## 2.2 Wavelet Representation and Frequency-Domain Visual Modeling

Based on the theory of multiresolution analysis [24], the wavelet transform utilizes a set of locally orthogonal filters to decompose two-dimensional features into low-frequency approximation sub-bands—which capture the overall contours—and directional high-frequency detail sub-bands—which characterize edges and textures. Furthermore, it allows for the precise reconstruction of spatial signals via an inverse transform [41]. Unlike traditional signal analysis methods, which are typically relegated to data preprocessing, recent research has increasingly integrated the wavelet transform directly into deep neural network architectures. For instance, MWCNN [42] replaces conventional pooling and upsampling operations with multi-level wavelet decomposition and inverse transformation, thereby expanding the receptive field while preventing the irreversible loss of spatial information. WaveCNets [43] incorporates Haar and Daubechies wavelets into the downsampling layers of convolutional networks to suppress interference from high-frequency random noise. Additionally, Focal Frequency Loss [44] enhances the consistency of high-frequency details during image reconstruction by applying weights to errors in the frequency domain.

With the advancement of semantic segmentation and semi-supervised medical image analysis, wavelet-based frequency band decomposition has been increasingly applied to the design of segmentation backbones and the development of unsupervised consistency modeling. WaveSNet [45] encapsulates the discrete wavelet transform and its inverse into downsampling and upsampling modules for segmentation networks, effectively preserving multi-scale structures and edge details while reducing spatial resolution. In the context of medical image segmentation, XNet [46] employs parallel branches for low-frequency and high-frequency feature extraction, exploring the synergistic fusion of these frequency components under both fully supervised and semi-supervised settings. Meanwhile, WT-BCP [47] combines wavelet-based frequency band decomposition with a bidirectional copy-paste strategy, leveraging a multi-input, multi-output network to strengthen consistency constraints within the frequency domain. Similarly, Yue et al. [16] introduced wavelet-based frequency replacement and edge enhancement for semi-supervised fetal ultrasound segmentation. Notably, high-frequency sub-bands encode edges, fine structures, and noise, whereas low-frequency sub-bands capture global anatomy and background. Proper processing and fusion of these sub-bands are therefore critical for detail preservation, noise suppression, and reconstruction quality [2]. Unlike prior wavelet-based approaches that primarily operate on input images or convolutional downsampling layers, our WMSR framework embeds frequency-decoupled wavelet operators both inside a multi-stage ViT encoder for low-frequency multi-scale context aggregation and at the encoder–decoder bottleneck for high-frequency spectral regularization.

## 2.3 Multi-Scale Context and Transformer Feature Adaptation

Owing to substantial scale variations across ultrasound lesions and anatomical structures, multi-scale context aggregation is central to segmentation network design. Convolution-based approaches including Inception [17], the DeepLab series [18, 19], and FPN [20] capture multi-scale semantics via parallel convolutions with diverse kernels, atrous spatial pyramid pooling, and cross-level feature pyramids. In contrast, standard ViTs [21] partition images into fixed-size patches and maintain a constant token resolution across all encoding depths, lacking the hierarchical spatial pyramid structure naturally present in convolutional networks. To address this, Swin Transformer [48] and SegFormer [49] restore hierarchical feature representations through techniques such as window-based attention and multi-scale designs that eliminate the need for explicit positional encodings. In the medical domain, TransUNet [50] and LeViT-UNet [51] integrate Transformer modules with U-shaped skip-connection architectures to balance global dependency modeling with local localization. For flat, fixed-resolution ViTs—such as the self-supervised, pretrained DINOv2 [13]—methods like DPT [23] extract tokens from various encoding depths, subsequently projecting and resampling them to construct multi-resolution decoding features. Meanwhile, ViT-Adapter [22] and AdaptFormer [52] explore the injection of local spatial inductive biases into frozen, pretrained ViTs via lightweight bypass modules or residual adapters.

Furthermore, with the growing adoption of large-scale, self-supervised visual backbones in medical image analysis [53], the challenge of efficiently adapting Transformer features—while keeping the pretrained encoder frozen—has emerged as a significant research focus. Beyond spatial bypass adapters, notable strategies include LoRA [54], which employs low-rank matrix decomposition to incrementally adapt linear projection weights, and Visual Prompt Tuning (VPT) [55], which incorporates learnable prompt vectors into the input or intermediate token sequences. However, existing feature adaptation strategies primarily rely on global linear mappings or single-scale spatial features, lacking an explicit mechanism to perform frequency-selective local multi-scale context aggregation across multiple ViT encoding depths. In contrast, our WMSR injects trainable WLMS modules across multiple frozen ViT layers to enrich multi-scale low-frequency context while leaving high-frequency detail pathways unmodified.

### 2.4 Random Feature Perturbation and Spectral Regularization

Stochastic feature perturbation (e.g., Dropout) suppresses neuronal co-adaptation and improves model generalization capabilities by applying random masking to features during training. Classic Dropout [25] zeroes activations independently by element, but convolutional feature maps are highly correlated at spatially adjacent positions, making element-level masking often insufficient to block the transmission of local redundant information. For this reason, SpatialDropout [26] instead randomly zeroes complete feature channels, and DropBlock [56] samples continuous local blocks in the feature space to mask them. In semi-supervised consistency learning, feature-level perturbation further evolves into an important means of constructing differentiated branch predictions, such as auxiliary random feature streams [37] or applying spatially complementary channel masks between dual views [14]. However, regardless of element-by-element, block-by-block, or whole-channel masking, the above operations directly act on spatial-domain features and cannot implement targeted constraints on high-frequency texture details while retaining low-frequency macro-semantic structures.

To overcome the limitations of spatial-domain perturbations, frequency-domain regularization has attracted growing interest. Spectral Dropout [57] introduced the dropout operation into the discrete cosine transform (DCT) domain to alleviate overfitting by masking weak-energy or high-frequency spectral coefficients. Subsequently, SWD [27] extended random masking to the 2D-DWT domain. It decomposes features via wavelet transforms and randomly drops high-frequency detail sub-bands. This design reduces the network’s reliance on specific local high-frequency responses while preserving the low-frequency approximate backbone. SWD has achieved promising regularization performance in image classification and object detection. Nevertheless, its effectiveness for ultrasound semantic segmentation remains unclear. In ultrasound images, high-frequency components are easily contaminated by speckle noise. Furthermore, it remains unexplored whether combining multi-scale low-frequency learning with SWD benefits semi-supervised segmentation. Therefore, this work introduces 2D SWD into the multi-stage encoder–decoder bottleneck under dual-strong-view consistency training. It maintains WLMS-enhanced low-frequency contours and introduces mild perturbations to high-frequency sub-bands.

## 3. Methods

In this section, we present the proposed WMSR framework for semi-supervised ultrasound image segmentation, which couples wavelet-domain multi-scale enhancement with frequency-selective spectral regularization. Section 3.1 provides an overview of the overall architecture of WMSR. Section 3.2 introduces the 2D Discrete Wavelet Transform (2D-DWT) formulation underlying our frequency-decoupled design. Sections 3.3 and 3.4 detail the Wavelet Low-Frequency Multi-Scale (WLMS) module and the Spectral Wavelet Dropout (SWD) with DPT decoding, respectively. Finally, Section 3.5 formulates the semi-supervised weak-to-strong consistency training objective.

### 3.1 Overall Architecture

WMSR (Wavelet Multi-Scale Enhancement and Spectral Regularization) is a semi-supervised framework designed for ultrasound image segmentation. It integrates the cross-scale feature extraction capability of wavelet-based low-frequency multi-scale enhancement, the high-frequency augmentation provided by spectral regularization, and the generalization advantages of semi-supervised segmentation (SSS) to improve segmentation performance. Fig. 2(a) depicts the overall network architecture of WMSR, which comprises a frozen pretrained ViT encoder, four multi-depth WLMS modules, an SWD regularization interface, and a Dense Prediction Transformer (DPT) decoder, trained within a teacher–student weak-to-strong consistency pipeline.

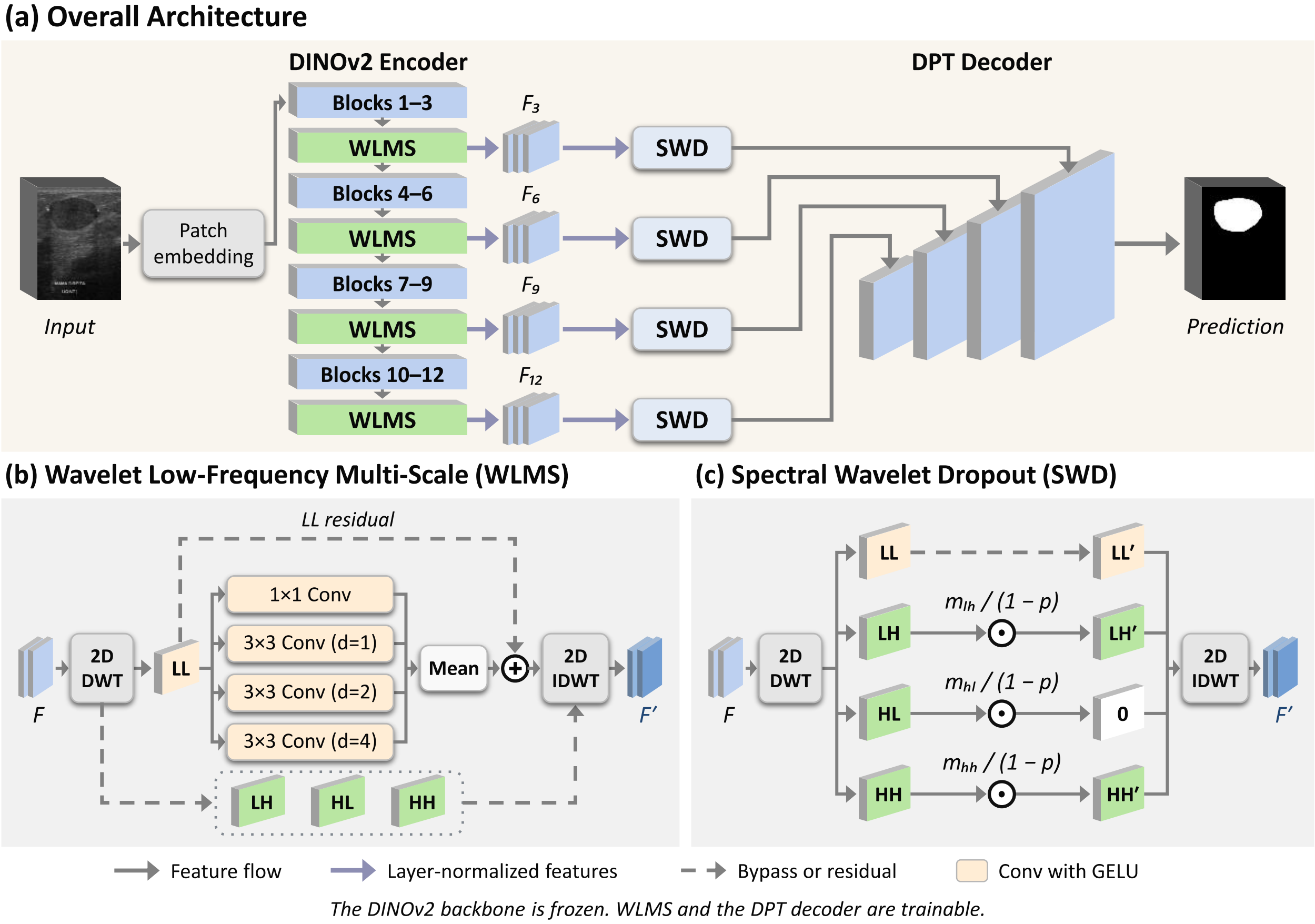

**Fig. 2.** Overall architecture of the proposed WMSR framework and its wavelet-domain modules. (a) Overall pipeline: the pretrained DINOv2 encoder parameters remain frozen during training, while the four WLMS modules inserted after blocks 3, 6, 9, and 12 and the DPT decoder are trainable; the SWD modules at the encoder–decoder bottleneck apply frequency-selective regularization before DPT decoding during training only. (b) WLMS performs four-branch multi-scale low-frequency convolution (each followed by GELU, as indicated in the legend) with element-wise averaging and an identity residual while keeping high-frequency sub-bands unaltered. (c) SWD preserves the LL sub-band via an unmodified bypass and stochastically masks high-frequency sub-bands with independent Bernoulli masks $m_{lh}$, $m_{hl}$, $m_{hh} \sim \text{Bernoulli}(1 - p)$ rescaled by $1 / (1 - p)$ during training prior to 2D-IDWT reconstruction (illustrated with HL dropped to 0).

Specifically, the encoder adopts a pretrained DINOv2-Small backbone [13] consisting of $L = 12$ ViT blocks with an embedding dimension of $C = 384$ and a patch size of $14$. Given an input ultrasound image $\mathbf{X} \in \mathbb{R}^{B \times 3 \times H \times W}$, the patch embedding layer projects $\mathbf{X}$ into a token grid of spatial dimensions $H_p \times W_p$, which is concatenated with a learnable [CLS] token and positional embeddings. Furthermore, weights of the pretrained DINOv2 backbone are kept frozen to preserve generalizable visual semantics while preventing overfitting when training with limited labeled ultrasound samples.

Building upon the pretrained encoder, WMSR introduces two novel complementary frequency-decoupled modules: (1) Wavelet Low-Frequency Multi-Scale (WLMS) Module. Four independent, trainable WLMS modules are inserted sequentially into Transformer blocks within DINOv2 (Fig. 2(a)–(b)). These modules aggregate multi-scale receptive-field context exclusively over the downsampled low-frequency approximation sub-band while passing high-frequency detail sub-bands through an unaltered residual bypass. (2) Spectral Wavelet Dropout (SWD). The four multi-depth readouts ($\mathbf{F}_3, \mathbf{F}_6, \mathbf{F}_9, \mathbf{F}_{12}$) are reshaped back into 2D spatial grids prior to being fed into the DPT decoder [23]. The proposed SWD (Fig. 2(c)) is adopted to replace the conventional spatial channel-level dropout operation [14] during training with unlabeled strongly-augmented inputs. It selectively drops high-frequency wavelet sub-bands with a predefined probability while keeping the low-frequency approximation sub-band intact. Finally, the DPT decoder fuses these four-level feature representations to generate pixel-wise segmentation predictions under teacher–student weak-to-strong consistency supervision.

## 3.2 Wavelet Transform

In WMSR, the two-dimensional discrete wavelet transform (2D-DWT) [24] serves as the foundational frequency-decoupling operator that enables independent processing of macroscopic anatomical morphology and fine-grained directional textures across the encoder and the bottleneck. Specifically, a one-level 2D-DWT decomposes a 2D ultrasound image or intermediate spatial feature map into one low-frequency approximation sub-band (LL) and three directional high-frequency detail sub-bands (LH, HL, and HH), as illustrated in Fig. 3.

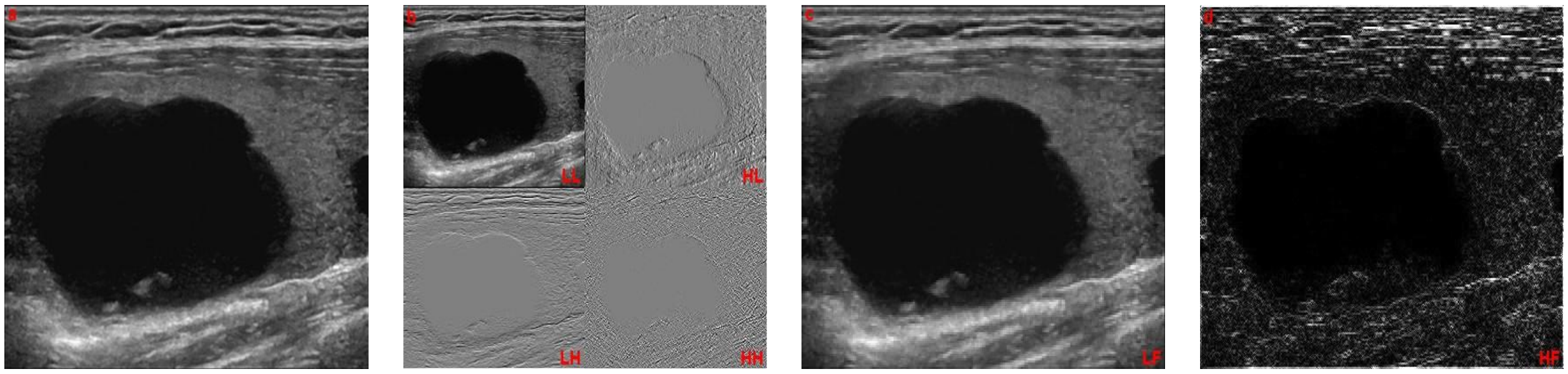

**Fig. 3.** Schematic diagram of the 2D Discrete Wavelet Transform (DWT) decomposition of an ultrasound image. (a) Original ultrasound image. (b) Four frequency sub-bands obtained via DWT decomposition, including the low-frequency approximation sub-band (LL) and the high-frequency sub-bands (LH, HL, and HH) that capture details in the horizontal, vertical, and diagonal directions, respectively. (c) Low-frequency (LF) image reconstructed from the LL sub-band, representing the overall contours and coarse-grained structures of the image. (d) High-frequency (HF) image generated by fusing the LH, HL, and HH sub-bands, highlighting local edges and fine-grained textures. Through frequency-domain decomposition, the macroscopic morphology and fine textures of the image are effectively decoupled.

The low-frequency sub-band (LL) is obtained by applying low-pass filters along both the horizontal and vertical directions, primarily preserving global structural information such as large tissue regions, lesion contours, and overall anatomical layout. Because LL concentrates the majority of the signal energy, it exhibits strong robustness against ultrasound speckle noise and low-contrast interference, providing a stable foundation for multi-scale regional context modeling.

In contrast, the three high-frequency sub-bands extract directional details through combinations of low-pass and high-pass filters along the horizontal and vertical axes, highlighting local intensity variations, tissue boundaries, and speckle textures: **(1) LH:** applies a low-pass filter horizontally and a high-pass filter vertically, focusing on capturing horizontal edges and directional texture features; **(2) HL:** applies a high-pass filter horizontally and a low-pass filter vertically, capturing vertical edge information; **(3) HH:** applies high-pass filters along both horizontal and vertical directions, highlighting diagonal edges and fine-grained texture variations.

Mathematically, the 2D-DWT achieves multi-scale and multi-directional localized spatial-frequency analysis through discrete filtering and dyadic downsampling. For a discrete 2D feature, the wavelet transform coefficients at scale $j$ and spatial translation $(u, v)$ are formulated in Eq. (1):

$$W_f(j, u, v) = 2^{-j} \sum_m \sum_n f(m, n) \, \psi^*\left(2^{-j}m - u, 2^{-j}n - v\right), \tag{1}$$

where $f(m, n)$ denotes the discrete 2D single-channel feature map, $\psi^*$ is the complex conjugate of the mother wavelet function $\psi$ (representing the general discrete wavelet projection before separable 2D filter-bank factorization), $j$ is the scale parameter, and $u$, $v$ are spatial translation parameters.

In WMSR, we apply one-level channel-wise 2D-DWT decomposition and invertible reconstruction (2D-IDWT) directly in feature space. Given an intermediate 2D feature map $\mathbf{F} \in \mathbb{R}^{B \times C \times H_f \times W_f}$ and a selected wavelet basis $\psi \in \{\text{Haar}, \text{db3}\}$, the forward decomposition $\mathcal{W}_\psi$ and inverse reconstruction $\mathcal{W}_\psi^{-1}$ are expressed in Eqs. (2) and (3):

$$\{\mathbf{LL}, \mathbf{LH}, \mathbf{HL}, \mathbf{HH}\} = \mathcal{W}_\psi(\mathbf{F}), \tag{2}$$

$$\mathbf{F} = \mathcal{W}_\psi^{-1}(\mathbf{LL}, \mathbf{LH}, \mathbf{HL}, \mathbf{HH}). \tag{3}$$

The spatial feature maps can be faithfully reconstructed after frequency-selective processing because the wavelet transform is invertible. Accordingly, WMSR adopts complementary wavelet-domain operations to enhance feature representation and regularize feature learning. Specifically, WLMS performs multi-scale residual aggregation within the low-frequency (LL) sub-band while preserving the high-frequency (LH, HL, and HH) sub-bands unchanged (Section 3.3). In contrast, SWD randomly masks the high-frequency sub-bands at the encoder–decoder bottleneck while retaining the LL sub-band intact, thereby introducing spectral perturbations to regularize feature learning and mitigate overfitting during training (Section 3.4).

## 3.3 Wavelet Low-Frequency Multi-Scale Module (WLMS)

In a ViT encoder, token grids maintain a fixed spatial resolution across all layers, lacking explicit multi-scale local inductive bias. Directly applying multi-scale spatial convolutions to raw feature maps blends macroscopic contour aggregation with fine-grained high-frequency texture, risking boundary oversmoothing. To decouple these behaviors, the WLMS module operates strictly on the spatial patch tokens after block $l \in \{3, 6, 9, 12\}$, leaving the [CLS] token untouched.

Specifically, let the token sequence output by block $l$ be partitioned into the class token $\mathbf{t}_l^{\text{cls}} \in \mathbb{R}^{B \times 1 \times C}$ and patch tokens $\mathbf{T}_l^{\text{patch}} \in \mathbb{R}^{B \times (H_p W_p) \times C}$. We reshape $\mathbf{T}_l^{\text{patch}}$ into a 2D feature map $\mathbf{F}_l \in$ $\mathbb{R}^{B \times C \times H_p \times W_p}$. Because $H_p$ or $W_p$ may be odd (e.g., $37 \times 37$), we first apply replicate padding along the right and bottom borders when needed to obtain even spatial dimensions, followed by a one-level 2D Haar DWT ($\mathcal{W}_{\text{Haar}}$) with zero-padding mode, as formulated in Eq. (4):

$$\{\mathbf{LL}_l, \mathbf{LH}_l, \mathbf{HL}_l, \mathbf{HH}_l\} = \mathcal{W}_{\text{Haar}}\big(\text{Pad}(\mathbf{F}_l)\big), \tag{4}$$

where $\mathbf{LL}_l \in \mathbb{R}^{B \times C \times \lceil H_p/2 \rceil \times \lceil W_p/2 \rceil}$ captures coarse-grained regional morphology and low-frequency context, while $\mathbf{LH}_l$, $\mathbf{HL}_l$, and $\mathbf{HH}_l$ encode horizontal, vertical, and diagonal high-frequency details, respectively.

As shown in Fig. 2(b), multi-scale contextual aggregation is restricted to $\mathbf{LL}_l$. Four parallel bias-free dense convolutional branches with distinct kernel sizes and dilation rates $\{(k_m, d_m)\}_{m=1}^{4} = \{(1,1), (3,1), (3,2), (3,4)\}$ are applied to $\mathbf{LL}_l$, each followed by a GELU activation function. Because $\mathbf{LL}_l$ resides at half spatial resolution, these four branches efficiently span effective receptive fields from fine local neighborhoods to broad anatomical contexts. The four branch outputs are aggregated via element-wise averaging and added back to $\mathbf{LL}_l$ through an identity residual connection, as defined in Eq. (5):

$$\mathbf{LL}'_l = \mathbf{LL}_l + \frac{1}{4} \sum_{m=1}^{4} \text{GELU}\left(\text{Conv}_{(k_m, d_m)}(\mathbf{LL}_l)\right). \tag{5}$$

Crucially, the three high-frequency sub-bands $\{\mathbf{LH}_l, \mathbf{HL}_l, \mathbf{HH}_l\}$ bypass convolutional filtering unchanged, avoiding unwarranted attenuation of subtle ultrasound boundaries. The enhanced low-frequency sub-band $\mathbf{LL}'_l$ and the unmodified high-frequency sub-bands are then transformed back to the spatial domain via the inverse Haar DWT ($\mathcal{W}_{\text{Haar}}^{-1}$) and cropped to the original patch grid size $(H_p, W_p)$, as expressed in Eq. (6):

$$\mathbf{F}'_l = \text{Crop}_{(H_p, W_p)}\left(\mathcal{W}_{\text{Haar}}^{-1}(\mathbf{LL}'_l, \mathbf{LH}_l, \mathbf{HL}_l, \mathbf{HH}_l)\right). \tag{6}$$

Finally, $\mathbf{F}'_l$ is flattened back to patch tokens and re-concatenated with $\mathbf{t}_l^{\text{cls}}$. For $l \in \{3, 6, 9\}$, the updated token sequence propagates sequentially into block $l + 1$, enabling deeper self-attention layers to interact with multi-scale low-frequency context; meanwhile, post-WLMS tokens at all four depths ($l \in \{3, 6, 9, 12\}$) pass through the backbone's LayerNorm to form the four encoder readouts. During training, non-reentrant gradient checkpointing is applied across frozen encoder blocks to maintain gradient flow to early WLMS modules with low memory overhead.

### 3.4 Spectral Wavelet Dropout (SWD) and DPT Decoding

In dual-strong-view consistency frameworks, spatial complementary channel dropout [14] drops entire feature channels across paired branches. However, zeroing out an entire channel removes both its low-frequency structural envelope and its high-frequency speckle noise simultaneously. To decouple structural preservation from texture regularization at the encoder–decoder bottleneck, we replace spatial complementary channel dropout with 2D Spectral Wavelet Dropout (SWD) [27], as illustrated in Fig. 2(c).

SWD is applied independently to each of the four post-LayerNorm readout feature maps $\mathbf{Z}_l \in \mathbb{R}^{B \times C \times H_p \times W_p}$ ($l \in \{3, 6, 9, 12\}$, corresponding to the four layer-normalized readouts $\{\mathbf{F}_3, \mathbf{F}_6, \mathbf{F}_9, \mathbf{F}_{12}\}$ in Fig. 2(a)) exclusively during training on the student's unlabeled strongly augmented branches; it is completely bypassed during labeled supervision, EMA teacher inference, validation, and testing. For a given readout $\mathbf{Z}_l$, we first perform a one-level 2D-DWT using the Daubechies-3 (db3) wavelet ($\mathcal{W}_{\mathrm{db3}}$) with zero-extension boundary handling, as given in Eq. (7):

$$\left\{\mathbf{LL}_l^{\mathrm{bn}}, \mathbf{LH}_l^{\mathrm{bn}}, \mathbf{HL}_l^{\mathrm{bn}}, \mathbf{HH}_l^{\mathrm{bn}}\right\} = \mathcal{W}_{\mathrm{db3}}(\mathbf{Z}_l). \tag{7}$$

Compared to the piecewise-constant Haar basis used inside WLMS, the smoother db3 basis provides better frequency localization for spectral regularization. During training, the low-frequency approximation sub-band $\mathbf{LL}_l^{\mathrm{bn}}$ is preserved intact ($\mathbf{LL}_l^{\mathrm{bn}\prime} = \mathbf{LL}_l^{\mathrm{bn}}$) so that macroscopic lesion contours enhanced by WLMS remain stable. Denoting each directional high-frequency detail sub-band compactly as $\mathbf{H}_{l,b}^{\mathrm{bn}}$ for $b \in \{\mathrm{LH}, \mathrm{HL}, \mathrm{HH}\}$, a scalar Bernoulli mask $m_{l,b} \sim \mathrm{Bernoulli}(1 - p)$ with drop probability $p = 0.1$ is independently sampled and broadcast across the entire batch, channel, and spatial dimensions of that readout. To preserve unbiased activation magnitudes during training, retained high-frequency sub-bands are rescaled by the inverse retention probability, as formulated in Eq. (8):

$$\mathbf{H}_{l,b}^{\mathrm{bn}\prime} = \frac{m_{l,b}}{1 - p} \cdot \mathbf{H}_{l,b}^{\mathrm{bn}}, \; m_{l,b} \sim \mathrm{Bernoulli}(1 - p), \; p = 0.1, \; b \in \{\mathrm{LH}, \mathrm{HL}, \mathrm{HH}\}. \tag{8}$$

The perturbed feature map is subsequently reconstructed via the inverse db3 DWT ($\mathcal{W}_{\mathrm{db3}}^{-1}$) and cropped back to $(H_p, W_p)$ via Eq. (9):

$$\hat{\mathbf{Z}}_l = \mathrm{Crop}_{(H_p, W_p)}\left(\mathcal{W}_{\mathrm{db3}}^{-1}\left(\mathbf{LL}_l^{\mathrm{bn}\prime}, \mathbf{LH}_l^{\mathrm{bn}\prime}, \mathbf{HL}_l^{\mathrm{bn}\prime}, \mathbf{HH}_l^{\mathrm{bn}\prime}\right)\right). \tag{9}$$

By stochastically suppressing directional high-frequency sub-bands with a mild probability ($p = 0.1$) while safeguarding $\mathbf{LL}_l^{\mathrm{bn}}$, SWD discourages the decoder from overfitting to spurious ultrasound speckle or isolated high-frequency artifacts, encouraging reliance on the multi-scale low-frequency structural representations strengthened by WLMS.

The resulting four feature maps $\{\hat{\mathbf{Z}}_3, \hat{\mathbf{Z}}_6, \hat{\mathbf{Z}}_9, \hat{\mathbf{Z}}_{12}\}$ are decoded by the DPT head [23] (Fig. 2(a)). Specifically, $1 \times 1$ projection convolutions map the 384-channel readouts to [48, 96, 192, 384] channels, followed by scale-resizing layers—transposed convolutions with ($k = 4, s = 4$) and ($k = 2, s = 2$) for $\hat{\mathbf{Z}}_3$ and $\hat{\mathbf{Z}}_6$, an identity mapping for $\hat{\mathbf{Z}}_9$, and a strided $3 \times 3$ convolution ($s = 2$) for $\hat{\mathbf{Z}}_{12}$—constructing a four-level spatial pyramid ($148 \times 148$, $74 \times 74$, $37 \times 37$, and $19 \times 19$ for $518 \times 518$ inputs). Each level is unified to 64 channels via $3 \times 3$ convolutions and progressively fused top-down through four RefineNet residual feature fusion blocks ($19 \rightarrow 37 \rightarrow 74 \rightarrow 148 \rightarrow 296$). Finally, a segmentation head ($3 \times 3$ Conv + ReLU + $1 \times 1$ Conv) produces class logits, which are bilinearly upsampled to the original input resolution $(H, W)$.

## 3.5 Semi-Supervised Consistency Training Objective

WMSR is trained end-to-end under a teacher–student weak-to-strong consistency framework. Given a labeled ultrasound image–mask pair $(\mathbf{X}^l, \mathbf{Y}^l)$ and an unlabeled image $\mathbf{X}^u$, the student network $f_\theta$ (with SWD disabled) predicts class logits on $\mathbf{X}^l$ and is supervised via pixel-wise cross-entropy over all valid pixels $\Omega$, as defined in Eq. (10):

$$\mathcal{L}_s = \frac{1}{|\Omega|} \sum_{i \in \Omega} \mathcal{L}_{\mathrm{CE}} \left( f_\theta \left( \mathbf{X}^l \right)_i, \mathbf{Y}_i^l \right). \tag{10}$$

For each unlabeled sample $\mathbf{X}^u$, a weakly augmented view $\mathbf{X}^w$ is forwarded through the EMA teacher $f_{\bar{\theta}}$ (without SWD) to produce class probabilities $\mathbf{P}^w = \mathrm{Softmax}\left( f_{\bar{\theta}}(\mathbf{X}^w) \right)$, hard pseudo-labels $\widehat{\mathbf{Y}}^w = \arg\max_c \mathbf{P}^w$, and a pixel-wise confidence mask $\mathbf{M}^w = \mathbb{I}(\max_c \mathbf{P}^w \geq \tau)$ with threshold $\tau = 0.95$. Two independently strongly augmented views $\mathbf{X}^{s_1}$ and $\mathbf{X}^{s_2}$ are further perturbed via CutMix—with the identical region permutations applied to $\widehat{\mathbf{Y}}^w$ and $\mathbf{M}^w$ to obtain spatially aligned supervision targets $\left( \widehat{\mathbf{Y}}^{s_k}, \mathbf{M}^{s_k} \right)$ for $k \in \{1, 2\}$—and processed by the student with SWD enabled ($f_\theta^{\mathrm{SWD}}$). The unsupervised consistency loss averages pixel-wise cross-entropy over both strong branches, as formulated in Eq. (11):

$$\mathcal{L}_u = \frac{1}{2|\Omega|} \sum_{k=1}^{2} \sum_{i \in \Omega} \mathbf{M}_i^{s_k} \mathcal{L}_{\mathrm{CE}} \left( f_\theta^{\mathrm{SWD}} (\mathbf{X}^{s_k})_i, \widehat{\mathbf{Y}}_i^{s_k} \right). \tag{11}$$

The overall training objective weights the supervised and unsupervised losses equally, as given in Eq. (12):

$$\mathcal{L}_{\mathrm{total}} = \frac{1}{2} (\mathcal{L}_s + \mathcal{L}_u). \tag{12}$$

During optimization, gradients update only the trainable WLMS modules and DPT decoder of $f_\theta$ while the pretrained DINOv2 encoder remains frozen. After each iteration $t$, the teacher weights $\bar{\theta}$ are updated via an exponential moving average $\bar{\theta}_t = \alpha_t \bar{\theta}_{t-1} + (1 - \alpha_t)\theta_t$, where $\alpha_t = \min(1 - 1/(t + 1), 0.996)$.

# 4. Experiments

## 4.1 Datasets

To comprehensively evaluate the effectiveness of the proposed WMSR framework, we conduct experiments on three publicly available medical ultrasound image segmentation datasets spanning breast lesions, thyroid nodules, and the common carotid artery:

- **BUS-BRA** [28]: This dataset contains 1,875 breast ultrasound images collected from 1,064 female patients using four ultrasound scanners. It includes both benign and malignant lesions whose boundaries were manually delineated by a senior ultrasonographer. The diversity of acquisition devices and lesion morphologies makes it well suited for evaluating breast lesion segmentation methods. In this study, the dataset is split into 1,312 training, 188 validation, and 375 testing images. Under the semi-supervised protocol, 1% (13 labeled and 1,299 unlabeled) and 5% (66 labeled and 1,246 unlabeled) of the training set are used as labeled data.
- **TN3K** [29]: This dataset comprises 3,493 thyroid ultrasound images acquired from multiple ultrasound devices and imaging views, accompanied by pixel-level thyroid nodule annotations. Low contrast between nodules and surrounding parenchyma, together with echo-similar background regions, poses substantial challenges for accurate boundary delineation. In this study, the dataset is split into 2,445 training, 349 validation, and 699 testing images, with semi-supervised partitions of 1% (25 labeled and 2,420 unlabeled) and 5% (122 labeled and 2,323 unlabeled) labeled training samples.

- **CCAUI** [30]: This dataset consists of 1,100 B-mode ultrasound images of the common carotid artery collected from 11 subjects (100 images per subject) at a resolution of $709 \times 749$ pixels, with vessel segmentation masks prepared by a technician and verified by a clinical expert. It supports the evaluation of carotid artery segmentation and geometric boundary analysis. In this study, the dataset is split into 770 training, 110 validation, and 220 testing images, with semi-supervised partitions of 1% (8 labeled and 762 unlabeled) and 5% (39 labeled and 731 unlabeled) labeled training samples.

## 4.2 Evaluation

We adopt three widely used quantitative metrics to evaluate segmentation performance: foreground Intersection over Union (IoU, %), Dice similarity coefficient (Dice, %), and the 95th percentile Hausdorff distance (HD95, in pixels). Specifically, IoU and Dice measure region-level overlap between predicted masks and ground-truth annotations, whereas HD95 quantifies worst-case boundary discrepancy while reducing sensitivity to isolated outliers. Higher IoU and Dice values (↑) together with lower HD95 values (↓) indicate superior segmentation accuracy and boundary precision.

## 4.3 Experimental Details

All experiments are conducted using PyTorch on a single NVIDIA GeForce RTX 4090 GPU. The proposed WMSR framework adopts a teacher–student weak-to-strong consistency paradigm [14] equipped with a frozen pretrained DINOv2-Small encoder [13] and a trainable DPT decoder [23]. Consistent with Sections 3.3 and 3.4, four trainable WLMS modules using the one-level 2D Haar wavelet are inserted after Transformer blocks 3, 6, 9, and 12, while SWD using the one-level 2D Daubechies-3 (db3) wavelet replaces spatial complementary channel dropout before DPT decoding. During training, SWD independently drops each high-frequency sub-band with probability $p = 0.1$ (shared across batch, channel, and spatial dimensions per readout) exclusively on the student's unlabeled strongly augmented branches, while keeping the low-frequency sub-band intact; SWD is disabled during labeled supervision, EMA teacher inference, validation, and testing.

For optimization, we employ AdamW with $\beta_1 = 0.9$, $\beta_2 = 0.999$, and a weight decay of 0.01. The initial learning rate for the trainable WLMS modules and DPT decoder is set to $2 \times 10^{-4}$ and follows a polynomial decay schedule with a power of 0.9. Each training iteration processes 2 labeled images and 2 unlabeled images per GPU, generating two independent strongly augmented views (via color jittering, random grayscale conversion, Gaussian blur, and CutMix [39]) for each unlabeled sample. All training images are randomly rescaled and cropped to $518 \times 518$ pixels. Pixel-wise cross-entropy loss is employed for both supervised learning and unsupervised weak-to-strong consistency learning, with a pseudo-label confidence threshold of $\tau = 0.95$. Teacher weights are updated via an exponential moving average (EMA) of the student parameters with a maximum decay coefficient of 0.996. Models are trained for 100 epochs across all three datasets using a fixed random seed of 0, and the student checkpoint achieving the highest foreground IoU on the validation set is selected for final test-set evaluation. For fair comparison, all competing semi-supervised baselines are trained and evaluated on the exact same dataset splits and 1%/5% labeled partitions.

## 4.4 Quantitative Comparison

As shown in Tables 1, 2, and 3, we conduct extensive comparisons between our proposed WMSR and several state-of-the-art semi-supervised semantic segmentation (SSS) methods across three ultrasound datasets: BUS-BRA, TN3K, and CCAUI, to evaluate the performance under different annotation ratios. Given the discrepancies in experimental settings among existing methods, we evaluated representative baselines including ADVENT [58], BCP [12], FixMatch [11], ICT [36], MT [9], UA-MT [10], URPC [33], and UniMatch V2 [14] under a unified framework and identical data splits to ensure fairness. Specifically, UniMatch V2 and WMSR share the identical frozen DINOv2-Small encoder and DPT decoder, whereas the seven convolutional baselines (ADVENT through URPC) are evaluated using their standard 2D U-Net CNN segmentation backbones under the exact same dataset splits and labeled partitions.

**Table 1.** Quantitative comparison of different semi-supervised segmentation methods on the BUS-BRA dataset under 1% and 5% labeled settings. HD95 is reported in pixels.

| Method | 1% labeled | | | 5% labeled | | |
| --- | --- | --- | --- | --- | --- | --- |
| | IoU (%) ↑ | Dice (%) ↑ | HD95 ↓ | IoU (%) ↑ | Dice (%) ↑ | HD95 ↓ |
| ADVENT [58] | 55.70 | 71.55 | 82.46 | 69.24 | 81.83 | 54.80 |
| BCP [12] | 69.79 | 82.21 | 52.87 | 74.65 | 85.48 | 37.49 |
| FixMatch [11] | 50.84 | 67.41 | 83.92 | 68.58 | 81.36 | 48.09 |
| ICT [36] | 58.58 | 73.88 | 75.10 | 71.30 | 83.25 | 47.95 |
| MT [9] | 56.94 | 72.57 | 69.32 | 69.20 | 81.80 | 52.47 |
| UA-MT [10] | 54.48 | 70.54 | 77.28 | 69.11 | 81.73 | 50.09 |
| URPC [33] | 52.33 | 68.70 | 79.72 | 71.11 | 83.11 | 55.01 |
| UniMatch V2 [14] | 80.29 | 89.07 | 20.16 | 80.78 | 89.37 | 22.49 |
| **Ours** | **82.70** | **90.53** | **15.11** | **83.31** | **90.90** | **21.22** |

As indicated in Table 1, we present the segmentation results of WMSR and other semi-supervised methods on the BUS-BRA dataset under limited annotation settings. Our method consistently outperforms all baselines across all evaluation metrics, demonstrating strong robustness under extremely low-supervision conditions.

Notably, under the 1% labeled setting, our model achieves an IoU of 82.70% and a Dice score of 90.53%, surpassing representative baselines such as BCP (69.79%/82.21%), ICT (58.58%/73.88%), ADVENT (55.70%/71.55%), and UniMatch V2 (80.29%/89.07%). More importantly, our method achieves the lowest HD95 (15.11), markedly lower than UniMatch V2 (20.16) and BCP (52.87), indicating significantly improved boundary accuracy and better spatial consistency, which are critical for clinical breast lesion assessment.

A similar performance advantage is observed in the 5% labeled setting. Achieving the highest IoU of 83.31% and Dice score of 90.90%, which outperform strong baselines such as BCP (74.65%/85.48%), ICT (71.30%/83.25%), and UniMatch V2 (80.78%/89.37%), our method also attains the lowest HD95 (21.22) among all compared methods. Although HD95 at 5% supervision is slightly higher than at 1% for both WMSR (21.22 vs. 15.11) and UniMatch V2 (22.49 vs. 20.16), this arises because checkpoints are selected by validation foreground IoU and the uniform default SWD rate ($p = 0.1$) provides relatively mild regularization under denser 5% supervision; as verified in Section 4.5.5 (Table 8), stronger spectral perturbation ($p = 0.4$) reduces 5% BUS-BRA HD95 to 14.55 while further raising Dice to 91.12%. Notably, WMSR trained with only 1% labeled images already surpasses all competing baselines trained with 5% labeled images, highlighting the strength of our approach in preserving structural integrity and producing anatomically accurate predictions under limited supervision.

**Table 2.** Quantitative comparison of different semi-supervised segmentation methods on the TN3K dataset under 1% and 5% labeled settings. HD95 is reported in pixels.

| Method | 1% labeled | | | 5% labeled | | |
| --- | --- | --- | --- | --- | --- | --- |
| | IoU (%) ↑ | Dice (%) ↑ | HD95 ↓ | IoU (%) ↑ | Dice (%) ↑ | HD95 ↓ |
| ADVENT [58] | 40.14 | 57.28 | 202.36 | 53.01 | 69.29 | 99.55 |
| BCP [12] | 42.42 | 59.57 | 185.88 | 53.89 | 70.04 | 84.88 |
| FixMatch [11] | 39.66 | 56.80 | 133.47 | 50.81 | 67.38 | 98.41 |
| ICT [36] | 44.21 | 61.31 | 118.34 | 49.08 | 65.84 | 98.65 |
| MT [9] | 39.00 | 56.11 | 117.95 | 51.42 | 67.92 | 102.00 |
| UA-MT [10] | 40.50 | 57.65 | 116.44 | 50.46 | 67.08 | 97.58 |
| URPC [33] | 38.04 | 55.11 | 131.40 | 50.76 | 67.34 | 143.07 |
| UniMatch V2 [14] | 68.22 | 81.11 | 66.92 | 69.93 | 82.31 | 66.39 |
| **Ours** | **69.47** | **81.99** | **57.10** | **71.74** | **83.55** | **50.58** |

As shown in Table 2, under both the 1% and 5% labeled annotation settings on the challenging TN3K thyroid nodule dataset, our method demonstrates consistently strong performance across all evaluation metrics, significantly outperforming a range of existing semi-supervised segmentation approaches.

In the 1% labeled setting, our model achieves an IoU of 69.47% and a Dice score of 81.99%, clearly surpassing semi-supervised methods such as ICT (44.21%/61.31%), BCP (42.42%/59.57%), UA-MT (40.50%/57.65%), and UniMatch V2 (68.22%/81.11%). Notably, in the boundary-focused metric, our method shows superior capability: HD95 is reduced to 57.10, which is substantially better than those of representative baselines like UniMatch V2 (66.92), UA-MT (116.44), and MT (117.95). These results indicate that our method is particularly effective in boundary modeling and spatial consistency despite low echo contrast and pronounced nodule scale heterogeneity.

Under the 5% labeled setting, as more annotated data become available, our method further improves its performance, reaching an IoU of 71.74% and a Dice score of 83.55%, continuing to outperform all semi-supervised baselines, such as BCP (53.89%/70.04%), ADVENT (53.01%/69.29%), MT (51.42%/67.92%), and UniMatch V2 (69.93%/82.31%). Especially for HD95, our method achieves 50.58, clearly outperforming UniMatch V2 (66.39), BCP (84.88), and UA-MT (97.58), demonstrating excellent boundary stability and shape preservation in complex thyroid ultrasound scenarios.

A comprehensive comparison of semi-supervised segmentation methods on the CCAUI dataset is shown in Table 3. Our proposed method achieves the best overall performance across both annotation settings. Under the 1% labeled condition, it attains an IoU of 90.73% and a Dice score of 95.14%, surpassing strong semi-supervised baselines such as BCP (83.89%/91.24%), FixMatch (81.65%/89.90%), UA-MT (77.98%/87.63%), and UniMatch V2 (90.21%/94.85%). In terms of the boundary-sensitive metric, our method shows remarkable improvement, with HD95 reduced to 7.80—the lowest among all compared methods. This suggests more precise boundary delineation, which is particularly important for compact carotid artery structures affected by surrounding speckle and acoustic artifacts.

**Table 3.** Quantitative comparison of different semi-supervised segmentation methods on the CCAUI dataset under 1% and 5% labeled settings. HD95 is reported in pixels.

| Method | 1% labeled | | | 5% labeled | | |
| --- | --- | --- | --- | --- | --- | --- |
| | IoU (%) ↑ | Dice (%) ↑ | HD95 ↓ | IoU (%) ↑ | Dice (%) ↑ | HD95 ↓ |
| ADVENT [58] | 76.44 | 86.65 | 104.99 | 86.65 | 92.85 | 38.46 |
| BCP [12] | 83.89 | 91.24 | 96.64 | 87.15 | 93.13 | 40.41 |
| FixMatch [11] | 81.65 | 89.90 | 75.82 | 88.19 | 93.72 | 39.44 |
| ICT [36] | 77.06 | 87.05 | 101.72 | 85.14 | 91.97 | 45.15 |
| MT [9] | 75.03 | 85.73 | 116.92 | 85.44 | 92.15 | 46.69 |
| UA-MT [10] | 77.98 | 87.63 | 95.10 | 86.38 | 92.69 | 65.30 |
| URPC [33] | 76.30 | 86.56 | 89.10 | 84.91 | 91.84 | 59.73 |
| UniMatch V2 [14] | 90.21 | 94.85 | 9.52 | 91.28 | 95.44 | 10.27 |
| **Ours** | **90.73** | **95.14** | **7.80** | **91.59** | **95.61** | **7.35** |

Similarly, our method maintains leading performance with an IoU of 91.59% and a Dice score of 95.61% under the 5% labeled setting. While the margin over UniMatch V2 (91.28% vs. 91.59%) in region-overlap metrics becomes narrower, a substantial advantage persists in HD95 (7.35 vs. 10.27), reflecting lower boundary error and better spatial consistency. Notably, compared to CNN-based baselines such as ADVENT (38.46), FixMatch (39.44), and BCP (40.41), our approach consistently yields considerably better performance in terms of HD95, reflecting more precise and smooth contour segmentation. These results demonstate the effectiveness of integrating wavelet-domain low-frequency multi-scale enhancement and high-frequency spectral regularization. The combination is particularly beneficial for structural precision and robustness under limited supervision.

## 4.5 Ablation Study

### 4.5.1 Effectiveness of Individual Modules

To quantify the individual contributions of WLMS and SWD within WMSR, we evaluate four architectural configurations on BUS-BRA, TN3K, and CCAUI under the 5% labeled setting, as summarized in Table 4. The baseline framework, without either wavelet-domain module, achieved Dice scores of 89.37%, 82.31%, and 95.44% on BUS-BRA, TN3K, and CCAUI, respectively. We then progressively incorporated WLMS into the frozen encoder, SWD at the encoder-decoder bottleneck, and finally both modules together to examine their individual and combined contributions..

Incorporating WLMS alone yields consistent gains across all three ultrasound benchmarks. Dice increases by +1.09% on BUS-BRA (to 90.46%), +0.70% on TN3K (to 83.01%), and +0.14% on CCAUI (to 95.58%), while HD95 drops sharply from 22.49 to 17.35 on BUS-BRA, from 66.39 to 54.38 on TN3K, and from 10.27 to 7.43 on CCAUI. By contrast, activating SWD on top of an unadapted frozen encoder slightly lowers performance on every benchmark, pulling Dice down to 89.03%, 80.92%, and 95.24% and inflating HD95 to 30.29, 68.96, and 12.91, respectively. When WLMS and SWD are coupled together, however, the full WMSR model attains the highest Dice across all three datasets (90.90% on BUS-BRA, 83.55% on TN3K, and 95.61% on CCAUI) alongside the lowest HD95 on TN3K (50.58, a 23.8% reduction relative to the base model) and CCAUI (7.35, a 28.4% reduction).

**Table 4.** Ablation study on the effectiveness of the WLMS and SWD modules across the BUS-BRA, TN3K, and CCAUI datasets (5% labeled setting). HD95 is reported in pixels.

| WLMS | SWD | BUS-BRA | | TN3K | | CCAUI | |
|---|---|---|---|---|---|---|---|
| | | Dice (%) ↑ | HD95 ↓ | Dice (%) ↑ | HD95 ↓ | Dice (%) ↑ | HD95 ↓ |
| ✗ | ✗ | 89.37 | 22.49 | 82.31 | 66.39 | 95.44 | 10.27 |
| ✓ | ✗ | 90.46 | **17.35** | 83.01 | 54.38 | 95.58 | 7.43 |
| ✗ | ✓ | 89.03 | 30.29 | 80.92 | 68.96 | 95.24 | 12.91 |
| ✓ | ✓ | **90.90** | 21.22 | **83.55** | **50.58** | **95.61** | **7.35** |

These results suggest that WLMS provides a more effective low-frequency representation, which may help establish the structural context needed for SWD-based high-frequency regularization to improve segmentation performance. Without WLMS, the frozen ViT encoder lacks an explicit mechanism for capturing multi-scale low-frequency context, potentially limiting the decoder's access to robust structural representations. Under this condition, randomly suppressing high-frequency subbands may further disrupt the unadapted feature representations, leading to performance degradation. In contrast, WLMS enriches multi-receptive-field low-frequency context across the encoder stages, providing a more comprehensive representation of lesion structure. This may allow SWD to regularize high-frequency responses more effectively by reducing sensitivity to speckle-related features while retaining the enhanced low-frequency structural information. Although WLMS alone achieves a lower HD95 on BUS-BRA than the combined configuration (17.35 vs. 21.22), integrating both modules yields the highest Dice scores across all three datasets and the best boundary accuracy on TN3K and CCAUI. These findings support the complementary roles of multi-scale low-frequency enhancement and high-frequency regularization in WMSR.

### 4.5.2 Effect of Wavelet-Domain Decoupling

A natural question is whether wavelet-domain frequency decoupling is truly necessary, or whether comparable gains could be obtained by performing multi-scale convolution and stochastic regularization directly on spatial feature maps. To verify the contribution of 2D-DWT in both modules, we evaluate three architectural variants on the BUS-BRA dataset under 1% and 5% labeled settings: WLMS-DWT, which applies 2D-DWT inside WLMS while replacing SWD with direct element-wise spatial feature dropout (at the same dropout rate $p = 0.1$) without wavelet transformation; SWD-DWT, which retains wavelet-domain SWD at the bottleneck while executing the identical four-branch multi-scale convolution directly on full-resolution spatial features inside the encoder without 2D-DWT; and ALL-DWT (our full WMSR), which performs wavelet-domain decoupling in both WLMS and SWD. The quantitative results are reported in Table 5.

**Table 5.** Ablation study on the necessity of wavelet-domain decoupling (DWT) in WLMS and SWD on the BUS-BRA dataset under 1% and 5% labeled settings. HD95 is reported in pixels.

| Variant | 1% labeled | | | 5% labeled | | |
| --- | --- | --- | --- | --- | --- | --- |
| | IoU (%) ↑ | Dice (%) ↑ | HD95 ↓ | IoU (%) ↑ | Dice (%) ↑ | HD95 ↓ |
| WLMS-DWT | 81.62 | 89.88 | 18.05 | 82.87 | 90.63 | 18.00 |
| SWD-DWT | 81.69 | 89.92 | 16.64 | 82.58 | 90.46 | **17.31** |
| ALL-DWT | **82.70** | **90.53** | **15.11** | **83.31** | **90.90** | 21.22 |

As shown in Table 5, ALL-DWT consistently achieves the best region-overlap performance under both supervision regimes and the strongest overall accuracy under extreme label scarcity. At the 1% labeled split, ALL-DWT reaches 82.70% IoU, 90.53% Dice, and 15.11 HD95, surpassing WLMS-DWT by +1.08% IoU, +0.65% Dice, and 2.94 pixels in HD95, and outperforming SWD-DWT by +1.01% IoU, +0.61% Dice, and 1.53 pixels in HD95. Under the 5% labeled split, ALL-DWT continues to lead in overlap metrics (83.31% IoU and 90.90% Dice), outperforming WLMS-DWT (82.87% / 90.63%) and SWD-DWT (82.58% / 90.46%).

These comparisons highlight why wavelet decomposition is essential in both stages rather than redundant. When DWT is omitted from the encoder (SWD-DWT), dilated multi-scale convolutions operate directly on raw spatial tokens where macroscopic lesion context and high-frequency speckle noise remain intertwined, weakening regional representation while incurring higher spatial computation on un-downsampled feature grids. Conversely, when DWT is removed from the bottleneck (WLMS-DWT), spatial element-wise dropout perturbs low-frequency anatomical structures indiscriminately alongside local texture noise, degrading pseudo-label consistency under scarce labels. Although SWD-DWT and WLMS-DWT yield slightly lower worst-case HD95 at 5% supervision (17.31 and 18.00 vs. 21.22), applying wavelet decoupling across both modules (ALL-DWT) delivers the most complete lesion masks across label ratios and the highest geometric accuracy in the most challenging 1% labeled regime.

### 4.5.3 Impact of Low-Frequency Structural Sub-Bands

To verify why multi-scale enhancement inside WLMS should prioritize the low-frequency approximation sub-band (LL) rather than high-frequency detail components, we perform a frequency-band removal experiment across all three ultrasound benchmarks under the 1% labeled setting. Specifically, without adding WLMS or SWD, we apply a one-level 2D-DWT after DINOv2 blocks 3, 6, 9, and 12, selectively zero out either the three high-frequency sub-bands (Drop_High) or the low-frequency sub-band (Drop_Low), and reconstruct the token grid via 2D-IDWT. Both perturbations are compared against Full-Band, which applies the identical one-level 2D-DWT and 2D-IDWT reconstruction at blocks 3, 6, 9, and 12 under the same training configuration while retaining all four wavelet sub-bands intact without sub-band removal. The quantitative outcomes are presented in Table 6.

A stark asymmetry emerges across all three anatomical benchmarks in Table 6. Removing the low-frequency LL sub-band (Drop_Low) causes severe performance collapse relative to Full-Band: Dice drops sharply by 11.29% on BUS-BRA (from 89.54% to 78.25%) and by 22.46% on the low-contrast TN3K thyroid dataset (from 81.58% to 59.12%), while HD95 escalates dramatically from 21.10 to 56.34 and from 70.98 to 118.32, respectively. Even on the compact CCAUI carotid dataset—where global vessel shape is relatively regular and Dice decreases moderately (94.91% to 93.77%)—discarding LL inflates HD95 more than 2.5-fold from 12.86 to 32.92. In contrast, removing all three high-frequency sub-bands (Drop_High) incurs substantially milder degradation on every benchmark (Dice of 84.38% on BUS-BRA, 74.79% on TN3K, and 93.95% on CCAUI; HD95 of 30.13, 98.75, and 15.33).

**Table 6.** Ablation study on the relative importance of low- and high-frequency wavelet sub-bands across the BUS-BRA, TN3K, and CCAUI datasets under the 1% labeled setting. HD95 is reported in pixels.

| Sub-band | BUS-BRA | | TN3K | | CCAUI | |
| --- | --- | --- | --- | --- | --- | --- |
| | Dice (%) ↑ | HD95 ↓ | Dice (%) ↑ | HD95 ↓ | Dice (%) ↑ | HD95 ↓ |
| Drop_High | 84.38 | 30.13 | 74.79 | 98.75 | 93.95 | 15.33 |
| Drop_Low | 78.25 | 56.34 | 59.12 | 118.32 | 93.77 | 32.92 |
| Full-Band | **89.54** | **21.10** | **81.58** | **70.98** | **94.91** | **12.86** |

Two critical design principles follow directly from these findings. First, the low-frequency LL sub-band carries the primary structural energy and macroscopic lesion semantics required for reliable localization under scarce annotations, explaining why concentrating multi-scale contextual aggregation on LL yields the strongest structural foundation. Second, Drop_High still noticeably underperforms Full-Band across every dataset (e.g., −5.16% Dice on BUS-BRA and −6.79% Dice on TN3K), demonstrating that high-frequency directional details remain indispensable for crisp boundary recovery and should be preserved via an unaltered residual bypass rather than eliminated outright.

#### 4.5.4 Sub-Band Selection for Multi-Scale Enhancement in WLMS

Building on the sub-band importance analysis above, we further verify which frequency pathway inside WLMS benefits most from multi-scale convolutional aggregation. On the BUS-BRA dataset (1% and 5% labeled splits), we compare placing the four-branch multi-scale convolution module exclusively on the high-frequency sub-bands (High), jointly on both low- and high-frequency sub-bands (All), and exclusively on the low-frequency approximation sub-band (Low, our default WLMS design), while holding the rest of the WMSR pipeline identical. Results are summarized in Table 7.

**Table 7.** Ablation study on multi-scale convolutional sub-band selection within WLMS on the BUS-BRA dataset under 1% and 5% labeled settings. HD95 is reported in pixels.

| Sub-band | 1% labeled | | | 5% labeled | | |
| --- | --- | --- | --- | --- | --- | --- |
| | IoU (%) ↑ | Dice (%) ↑ | HD95 ↓ | IoU (%) ↑ | Dice (%) ↑ | HD95 ↓ |
| High | 82.60 | 90.47 | 22.38 | 82.48 | 90.40 | 25.35 |
| All | 81.44 | 89.77 | 20.04 | 81.82 | 90.00 | **18.24** |
| Low | **82.70** | **90.53** | **15.11** | **83.31** | **90.90** | 21.22 |

As reported in Table 7, confining multi-scale enhancement to the low-frequency sub-band (Low) achieves the highest IoU and Dice scores under both annotation settings (82.70% IoU / 90.53% Dice at 1%, and 83.31% IoU / 90.90% Dice at 5%) while slashing 1% HD95 to 15.11—substantially lower than High (22.38) and All (20.04). Applying dilated multi-scale convolutions only to high-frequency sub-bands (High) fails to improve with additional labeled samples (IoU slipping from 82.60% to 82.48% and HD95 worsening to 25.35 at 5% supervision), because wide-receptive-field filtering over oscillatory high-frequency bands amplifies and spreads localized ultrasound speckle. Similarly, filtering both pathways simultaneously (All) introduces redundant trainable parameters into noisy high-frequency channels under scarce supervision, lowering IoU by 1.26% at 1% and 1.49% at 5% compared with Low. Although All attains a slightly lower HD95 at 5% labels (18.24 vs. 21.22), its consistent deficit in IoU and Dice confirms that restricting multi-scale aggregation to LL while passing high-frequency details unmodified offers the most effective and generalizable design.

### 4.5.5 Ablation Study on the SWD Dropout Probability

Because the intensity of spectral perturbation governs the balance between speckle suppression and edge preservation, we sweep the SWD high-frequency dropout probability in Eq. (8) over $p \in \{0.1, 0.2, 0.3, 0.4, 0.5\}$ on the BUS-BRA dataset under both 1% (13 labeled scans) and 5% (66 labeled scans) supervision. All remaining hyperparameters are held constant, and the quantitative outcomes are reported in Table 8.

**Table 8.** Ablation study on different SWD high-frequency dropout probabilities on the BUS-BRA dataset under 1% and 5% labeled settings. HD95 is reported in pixels.

| $p$ | 1% labeled | | | 5% labeled | | |
| --- | --- | --- | --- | --- | --- | --- |
| | IoU (%) ↑ | Dice (%) ↑ | HD95 ↓ | IoU (%) ↑ | Dice (%) ↑ | HD95 ↓ |
| 0.1 | **82.70** | **90.53** | **15.11** | 83.31 | 90.90 | 21.22 |
| 0.2 | 81.88 | 90.04 | 17.32 | 83.40 | 90.95 | 17.00 |
| 0.3 | 81.09 | 89.56 | 18.56 | 83.37 | 90.93 | 16.08 |
| 0.4 | 81.15 | 89.60 | 19.32 | **83.69** | **91.12** | **14.55** |
| 0.5 | 81.51 | 89.82 | 19.30 | 83.07 | 90.75 | 16.63 |

Two distinct regimes emerge as annotation density varies. Under the highly scarce 1% labeled split, mild perturbation at $p = 0.1$ delivers the strongest results on every metric, reaching 82.70% IoU, 90.53% Dice, and 15.11 HD95. Raising the dropout probability to $p = 0.2$–$0.5$ consistently degrades accuracy (IoU declining to 81.09%–81.88% and Dice to 89.56%–90.04%) while pushing HD95 up to 17.32–19.32. When labeled examples are very few, aggressive high-frequency masking enlarges perturbation variance between strongly augmented student views and weakens pseudo-label agreement. Under the 5% labeled split, richer supervised anchors allow the network to tolerate and profit from heavier spectral regularization. Performance improves steadily from $p = 0.1$ (83.31% IoU, 90.90% Dice, 21.22 HD95) to a peak at $p = 0.4$, where IoU reaches 83.69%, Dice climbs to 91.12%, and HD95 drops to 14.55; increasing further to $p = 0.5$ causes over-regularization and pulls performance back to 83.07% IoU, 90.75% Dice, and 16.63 HD95. Rather than tuning $p$ per dataset or label ratio, we adopt $p = 0.1$ uniformly throughout all main experiments to ensure reliable generalization in the most annotation-limited regime.

### 4.5.6 Effect of Sub-Band Selection in SWD

A central design choice of SWD is safeguarding the low-frequency approximation sub-band (LL) while restricting stochastic masking solely to the directional high-frequency detail sub-bands (LH, HL, and HH). To evaluate this frequency-selective regularization strategy directly, we compare three dropout targets on BUS-BRA at the fixed rate $p = 0.1$: masking only high-frequency sub-bands (High, our default strategy), masking only the low-frequency sub-band (Low), and masking all four sub-bands indiscriminately (All). The results under 1% and 5% labeled settings are listed in Table 9.

**Table 9.** Ablation study on different sub-band dropout strategies in SWD on the BUS-BRA dataset under 1% and 5% labeled settings. HD95 is reported in pixels.

| Sub-band | 1% labeled | | | 5% labeled | | |
| --- | --- | --- | --- | --- | --- | --- |
| | IoU (%) ↑ | Dice (%) ↑ | HD95 ↓ | IoU (%) ↑ | Dice (%) ↑ | HD95 ↓ |
| High | **82.70** | **90.53** | **15.11** | **83.31** | **90.90** | 21.22 |
| Low | 81.90 | 90.05 | 17.35 | 82.82 | 90.60 | **16.91** |
| All | 80.85 | 89.41 | 18.86 | 82.77 | 90.57 | 19.59 |

Under the 1% labeled setting, selectively masking high-frequency sub-bands (High) outperforms both alternatives across all metrics (82.70% IoU, 90.53% Dice, and 15.11 HD95). Perturbing only the low-frequency sub-band (Low) reduces IoU by 0.80% (to 81.90%), lowers Dice by 0.48% (to 90.05%), and increases HD95 to 17.35, while indiscriminately dropping all sub-bands (All) causes the largest deterioration (80.85% IoU, 89.41% Dice, and 18.86 HD95). Because LL encodes macroscopic lesion layout, corrupting it under scarce labels directly undermines global region localization. Under the 5% labeled setting, High continues to achieve the highest region-overlap accuracy (83.31% IoU and 90.90% Dice), surpassing both Low (82.82% / 90.60%) and All (82.77% / 90.57%). Although Low records a lower HD95 (16.91) at 5% supervision—where richer labeled anchors partially buffer coarse structural perturbations against extreme boundary outliers—its lower IoU and Dice reflect weaker overall mask completeness. Together, these findings confirm that preserving low-frequency structure while selectively regularizing high-frequency sub-bands is the most reliable strategy for semi-supervised ultrasound segmentation.

### 4.5.7 Choice of Wavelet Basis in SWD

WLMS leverages the compact Haar wavelet within the encoder to retain sharp local transitions in multi-scale low-frequency fusion, whereas SWD adopts the smoother Daubechies-3 (db3) wavelet at the encoder-decoder bottleneck for spectral dropout. To justify this basis choice empirically, we compare db3 and Haar inside SWD on the BUS-BRA and CCAUI datasets under the 5% labeled setting, with all other architectural and training configurations fixed. The results are summarized in Table 10.

**Table 10.** Ablation study on different wavelet bases for SWD on the BUS-BRA and CCAUI datasets under the 5% labeled setting. HD95 is reported in pixels.

| Wavelet Basis | BUS-BRA | | | CCAUI | | |
| --- | --- | --- | --- | --- | --- | --- |
| | IoU (%) ↑ | Dice (%) ↑ | HD95 ↓ | IoU (%) ↑ | Dice (%) ↑ | HD95 ↓ |
| db3 | **83.31** | **90.90** | 21.22 | **91.59** | **95.61** | **7.35** |
| Haar | 81.93 | 90.07 | **21.09** | 91.54 | 95.58 | 7.46 |

As shown in Table 10, db3 outperforms Haar across region-overlap metrics on both benchmarks and delivers clear gains in speckle-heavy breast ultrasound. On BUS-BRA, switching SWD from Haar to db3 improves IoU by +1.38% (from 81.93% to 83.31%) and Dice by +0.83% (from 90.07% to 90.90%), while keeping HD95 virtually unchanged (21.22 vs. 21.09, a negligible difference of 0.13 pixels). On the CCAUI carotid dataset, db3 achieves better scores across all three metrics (91.59% vs. 91.54% IoU, 95.61% vs. 95.58% Dice, and 7.35 vs. 7.46 HD95).

These results reflect differences in the frequency-localization properties of the two wavelet families. The piecewise-constant Haar wavelet has only one vanishing moment and a two-tap discontinuous filter. It suffers from evident spectral leakage across the low- and high-frequency boundary. When high-frequency sub-bands are randomly zeroed in SWD, Haar may leak perturbation energy into smooth structural regions and produce blocky reconstruction artifacts. By contrast, db3 has three vanishing moments and a smoother six-tap filter with improved frequency selectivity. It cleanly separates slowly varying anatomical structures (LL) from oscillatory speckle noise (LH, HL, HH). Accordingly, db3 allows SWD to mitigate high-frequency speckle overfitting while introducing little structural distortion. This justifies its use instead of Haar for spectral regularization..

#### 4.5.8 Cross-Dataset Generalization Analysis

In clinical ultrasound practice, segmentation models are frequently deployed across distinct imaging devices, acquisition protocols, and anatomical sites where target appearance and acoustic speckle statistics diverge substantially from the training distribution. To evaluate cross-domain transferability without target-domain fine-tuning, we directly test all models trained on the 1% and 5% labeled BUS-BRA breast ultrasound splits on the unseen TN3K thyroid nodule dataset. Because BUS-BRA and TN3K differ markedly in anatomical background, lesion echogenicity, probe characteristics, and surrounding parenchymal texture, this zero-shot cross-organ protocol provides a stringent benchmark for generalization. The quantitative results are reported in Table 11.

**Table 11.** Cross-dataset generalization performance on the TN3K dataset using models trained on 1% and 5% labeled BUS-BRA samples. HD95 is reported in pixels.

| Method | 1% labeled | | | 5% labeled | | |
| --- | --- | --- | --- | --- | --- | --- |
| | IoU (%) ↑ | Dice (%) ↑ | HD95 ↓ | IoU (%) ↑ | Dice (%) ↑ | HD95 ↓ |
| ADVENT [58] | 20.13 | 33.52 | 168.93 | 20.20 | 33.61 | 182.15 |
| BCP [12] | 25.07 | 40.09 | 151.19 | 21.04 | 34.77 | 154.88 |
| FixMatch [11] | 17.08 | 29.18 | 163.40 | 22.21 | 36.35 | 156.07 |
| ICT [36] | 22.33 | 36.51 | 154.83 | 23.35 | 37.87 | 166.20 |
| MT [9] | 21.46 | 35.33 | 148.24 | 21.42 | 35.28 | 168.49 |
| UA-MT [10] | 19.22 | 32.25 | 165.38 | 24.76 | 39.70 | 158.09 |
| URPC [33] | 21.39 | 35.25 | 166.93 | 24.42 | 39.26 | 163.96 |
| UniMatch V2 [14] | 48.80 | 65.59 | 98.56 | 49.40 | 66.13 | 101.13 |
| **Ours** | **49.79** | **66.48** | **89.76** | **50.45** | **67.07** | **89.31** |

As shown in Table 11, severe domain shift between breast lesions and thyroid nodules causes pronounced performance degradation across all conventional CNN-based semi-supervised baselines. Under the 1% labeled source setting, methods such as FixMatch, UA-MT, ADVENT, URPC, MT, ICT, and BCP do not exceed 25.07% IoU and 40.09% Dice, with HD95 exceeding 148 pixels (148.24–168.93), indicating heavy overfitting to source-domain breast tissue textures. By contrast, WMSR achieves the strongest generalization across every metric, reaching 49.79% IoU, 66.48% Dice, and 89.76 HD95—exceeding the best CNN baseline (BCP) by +24.72% IoU and +26.39% Dice while lowering HD95 by 58.48 pixels relative to MT (148.24). Compared with the strongest overall baseline, UniMatch V2 (48.80% IoU, 65.59% Dice, and 98.56 HD95), WMSR further improves IoU by +0.99% and Dice by +0.89%, while reducing HD95 by 8.80 pixels. Under the 5% labeled source setting, this advantage widens further: WMSR attains 50.45% IoU, 67.07% Dice, and 89.31 HD95, surpassing UniMatch V2 (49.40% IoU, 66.13% Dice, and 101.13 HD95) by +1.05% IoU, +0.94% Dice, and a substantial 11.82-pixel reduction in HD95.

Notably, increasing source-domain supervision from 1% to 5% exposes an important generalization trade-off in competing approaches. Several baselines—including ADVENT (168.93 to 182.15), BCP (151.19 to 154.88, alongside a 5.32% drop in Dice), ICT (154.83 to 166.20), MT (148.24 to 168.49), and even UniMatch V2 (98.56 to 101.13)—experience worse boundary error (higher HD95) on TN3K when trained with more BUS-BRA labels, reflecting progressive specialization to source-specific breast speckle and background clutter. In contrast, WMSR improves monotonically across all three metrics as source supervision increases (+0.66% IoU, +0.59% Dice, and a 0.45-pixel reduction in HD95). This cross-dataset stability stems directly from the complementary frequency-decoupled design of WMSR: WLMS confines multi-scale contextual aggregation to the low-frequency approximation sub-band (LL), emphasizing macroscopic lesion geometry and coarse echogenic contrast that transfer naturally across organs, whereas SWD stochastically perturbs high-frequency detail sub-bands (LH, HL, and HH) during consistency training to suppress reliance on scanner- and organ-specific speckle signatures. Consequently, WMSR achieves both higher cross-dataset overlap accuracy and markedly tighter geometric contours under unseen ultrasound distributions.

## 4.6 Visualization Results

As shown in Figs. 4, 5, and 6, representative qualitative results of our method and eight semi-supervised baselines (ADVENT, BCP, FixMatch, ICT, MT, UA-MT, URPC, and UniMatch V2) trained with 5% labeled samples on the BUS-BRA, TN3K, and CCAUI datasets are presented, respectively. Each figure displays four randomly selected test samples arranged vertically. For Figs. 4 and 5, each sample is shown from left to right as the input ultrasound image, ground truth (GT), competing baseline predictions, and our model's prediction; for Fig. 6, the left column displays the ground-truth carotid mask overlaid on the ultrasound image, followed by the Grad-CAM class activation maps of each method.

On the BUS-BRA dataset (Fig. 4), our method accurately segments breast lesions across diverse scales and acoustic appearances, with predictions closely matching the ground truth. For compact, well-circumscribed hypoechoic lesions (Row 1), most methods recover the primary target, although ADVENT and BCP produce minor false-positive specks in the lower-left background and UA-MT under-segments the upper boundary, whereas WMSR yields a smooth, artifact-free mask closely matching the ground-truth profile. On large, heterogeneous lesions with internal echogenicity variations (Row 2), all seven CNN-based baselines suffer severe internal cavities and fragmented interiors because localized spatial convolutions fail to propagate coherent regional context across the full lesion extent; although UniMatch V2 preserves overall interior completeness, it slightly under-extends the left margin and exhibits mild flattening along the right border, whereas WMSR accurately recovers the full convex contour. Similarly, on elongated lesions traversed by low-contrast acoustic shadowing (Row 3), the CNN-based baselines split the target into disconnected fragments (with FixMatch additionally predicting an isolated false-positive island below), while UniMatch V2 retains connectivity yet slightly blunts the upper-left and lower-right contour geometry. On low-contrast oval masses (Row 4), CNN-based baselines exhibit jagged protrusions and pinched left tips and UniMatch V2 slightly truncates the right end, whereas WMSR produces solid, structurally continuous masks with smooth boundary adherence across all four cases, directly reflecting the multi-scale low-frequency regional aggregation of WLMS.

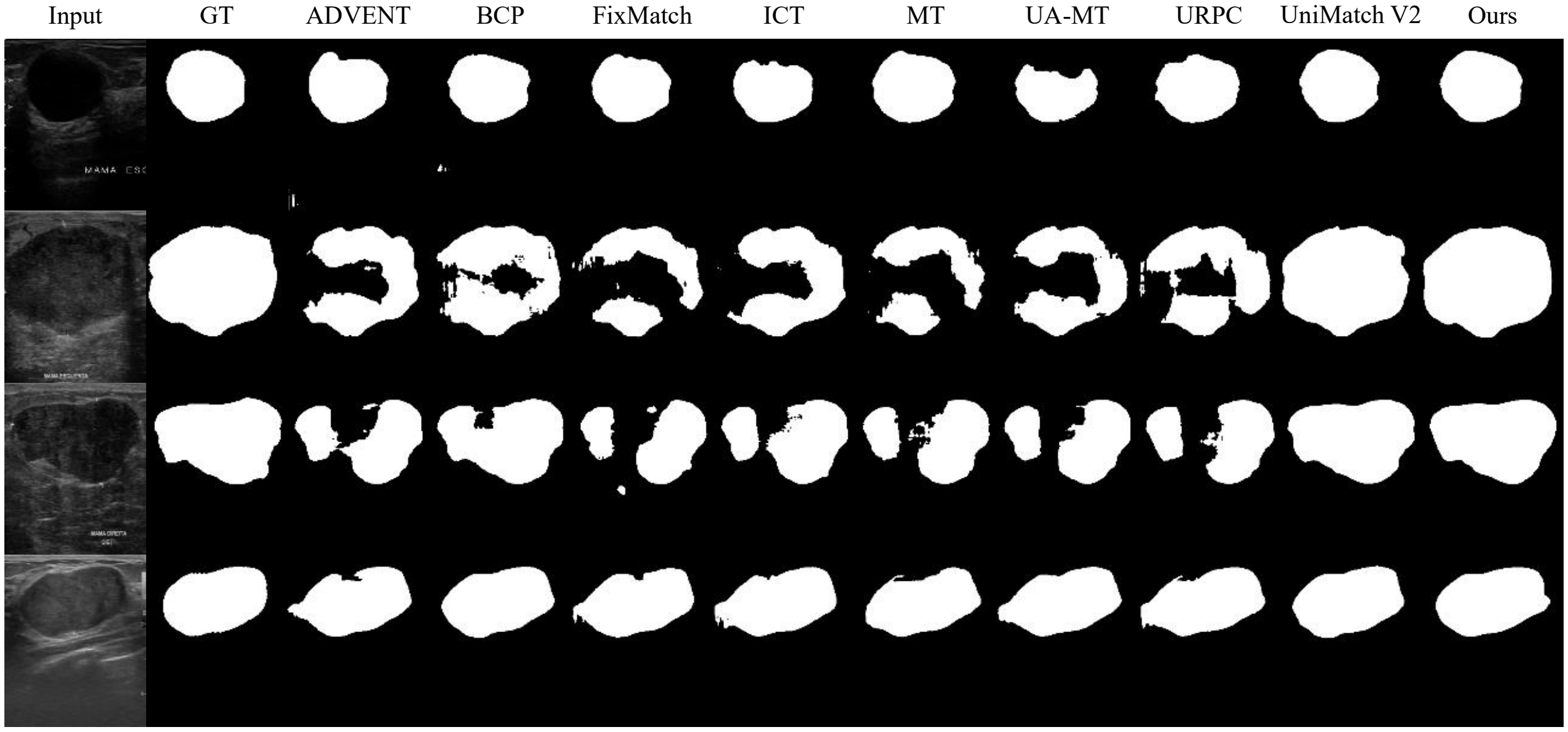

**Fig. 4.** Qualitative segmentation comparison of representative semi-supervised models trained with 5% labeled samples on the BUS-BRA dataset. From left to right: input ultrasound image, ground truth (GT), competing baselines, and our WMSR method.

Despite considerable speckle noise, low tissue contrast, and pronounced scale heterogeneity in the TN3K dataset (Fig. 5), our model maintains stable structural recognition from compact nodules to large field-spanning lesions. In heterogeneous nodules containing cystic components (Row 1) and small low-contrast nodules embedded in speckled thyroid parenchyma (Row 2), CNN-based baselines exhibit severe lower-edge notches, protruding false positives (ADVENT, FixMatch, MT), and scattered speckle-induced noise (FixMatch, ICT, URPC); while UniMatch V2 avoids gross fragmentation, it introduces a shallow bottom indentation in Row 1 and slightly narrows the lower-right margin in Row 2. In mixed-echo rounded nodules (Row 3), MT, UA-MT, and URPC suffer interior holes and deep bottom-left notches, and UniMatch V2 slightly compresses the horizontal width relative to the ground truth. On very large nodules occupying most of the imaging plane (Row 4), all seven CNN-based baselines severely under-segment the lower interior region, whereas UniMatch V2 recovers the bulk interior yet flattens the rounded lower-left curvature. Across all scales—from small low-contrast nodules to large field-spanning lesions—WMSR consistently preserves global shape integrity and produces clean, smooth boundaries closely aligned with the ground truth.

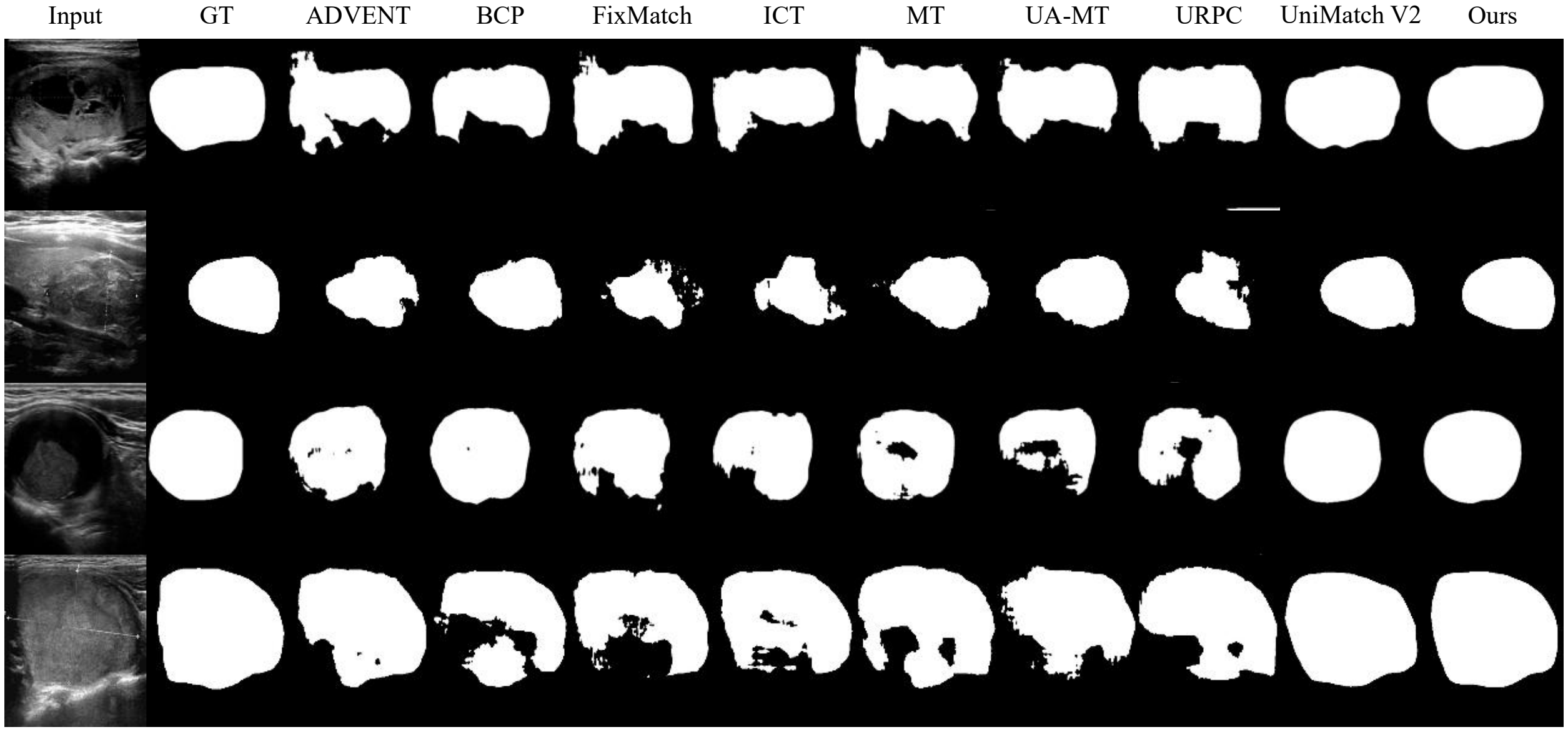

**Fig. 5.** Qualitative segmentation comparison of representative semi-supervised models trained with 5% labeled samples on the TN3K dataset. From left to right: input ultrasound image, ground truth (GT), competing baselines, and our WMSR method.

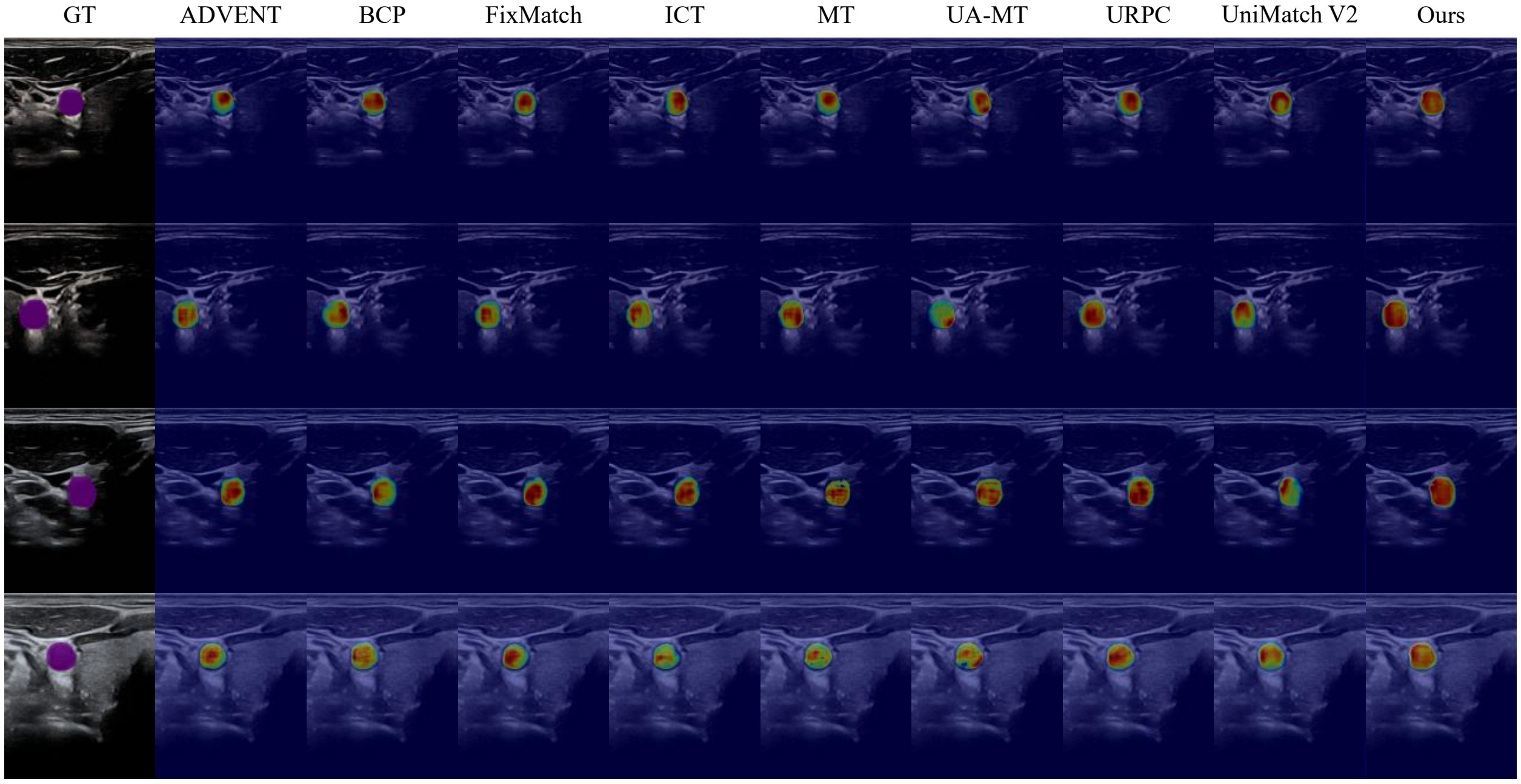

**Fig. 6.** Grad-CAM activation comparison of semi-supervised segmentation models trained with 5% labeled samples on the CCAUI dataset. Left column shows ground-truth carotid artery masks overlaid on ultrasound images; remaining columns compare class activation maps of competing baselines and our WMSR method.

Overall, WMSR achieves consistent and precise segmentation performance across diverse imaging conditions and anatomical variations, validating its robustness and practical applicability. To further examine internal feature localization on small vascular targets, Fig. 6 compares Grad-CAM activation maps on four CCAUI carotid artery test samples. While all eight competing baselines generally localize the arterial lumen, their activation maps frequently display uneven internal intensity with cooler low-response pockets—evident in CNN-based baselines such as UA-MT (Rows 2 and 4) and MT/ICT (Rows 3 and 4), as well as in UniMatch V2 (cooler lower-lumen responses in Rows 2 and 4 and a notably weakened right-side response in Row 3)—alongside slight contour misalignment along the vessel wall or faint spurious activations in adjacent tissue layers (e.g., URPC in Row 4). By contrast, WMSR generates highly concentrated, spatially uniform high-activation responses tightly confined within the entire carotid lumen across all four cases, with sharp intensity transitions along the vascular wall and negligible background leakage. This visual evidence confirms that combining low-frequency multi-scale enhancement with high-frequency spectral regularization improves both structural completeness and boundary discrimination against ultrasound speckle.

## 4.7 Discussion

In this study, we introduced WMSR to address scale heterogeneity, acoustic speckle interference, and scarce pixel-level annotations in semi-supervised ultrasound image segmentation. When validated across three separate clinical benchmarks (BUS-BRA, TN3K, CCAUI) and in the zero-shot cross-dataset transfer setting from breast to thyroid ultrasound, the proposed frequency-decoupled design consistently surpasses competing semi-supervised baselines with respect to both overlap accuracy and boundary precision. Beyond these improvements, our systematic empirical investigations revealed two important observations. First, multi-scale low-frequency structural enhancement and high-frequency spectral regularization are functionally interdependent: stochastic suppression of high-frequency components is effective only when coherent multi-scale low-frequency context has been established across encoder layers. Second, under severe acoustic shadowing and ambiguous lesion boundaries, region-overlap performance and worst-case geometric boundary accuracy do not necessarily improve in parallel. These two observations provide further insights into the complementary roles and limitations of the two proposed modules and motivate future extensions of the overall framework.

Regarding the Wavelet Low-Frequency Multi-Scale (WLMS) module, decoupling multi-scale contextual aggregation into the low-frequency sub-band exerts a direct positive impact on semi-supervised learning. When labeled ultrasound scans are extremely scarce, pseudo-labels generated from unlabeled images are particularly prone to internal fragmentation on large lesions and background leakage around speckled edges. WLMS aggregates multi-receptive-field context within the low-frequency approximation subband while directly preserving high-frequency details through a bypass connection. This design promotes coherent lesion representations and improves pseudo-label quality without amplifying speckle artifacts, with modest additional computational overhead. Nevertheless, WLMS relies on a fixed single-level Haar wavelet transform and predefined dilation rates, which may not adequately accommodate variations in noise characteristics, acoustic attenuation, and spatial-frequency distributions across ultrasound probes, imaging depths, and anatomical structures. Future work could investigate learnable wavelet lifting schemes and adaptive multi-level frequency decomposition to improve its adaptability to diverse ultrasound acquisition conditions.

Additionally, the 2D Spectral Wavelet Dropout (SWD) strategy randomly perturbs directional high-frequency subbands while preserving low-frequency structural information, thereby reducing overfitting to spurious ultrasound speckle during weak-to-strong consistency training. It complements WLMS by regularizing high-frequency representations once coherent multi-scale low-frequency context has been established across encoder layers. However, SWD employs a fixed dropout probability throughout training, which may limit its flexibility under different supervision settings. Our ablation results suggest that the optimal perturbation strength varies with the proportion of labeled data, indicating that a fixed masking rate may not be equally effective across different label regimes. Future work could explore curriculum-based or confidence-adaptive spectral dropout to dynamically adjust the perturbation strength according to the evolving reliability of pseudo-labels..

Beyond these module-specific limitations, several directions warrant further investigation to extend WMSR beyond 2D ultrasound images. The proposed frequency-decoupled strategies may be adapted to MRI, CT, OCT and histopathological imaging to broaden applicability, as structural features and noise display distinct frequency patterns across different modalities. Another promising direction is to extend WMSR to 3D volumetric ultrasound and other volumetric imaging modalities using 3D discrete wavelet transforms, enabling the modeling of inter-slice anatomical continuity that cannot be fully captured by 2D slice-wise processing. In addition, integrating WMSR with active learning to identify the most informative samples for expert annotation, together with further validation on larger multi-center clinical cohorts, may improve annotation efficiency and provide stronger evidence of its generalizability and practical applicability.

# 5. Conclusion

In this work, we propose WMSR, a frequency-decoupled semi-supervised framework tailored for ultrasound image segmentation under scarce annotations. The Wavelet Low-Frequency Multi-Scale (WLMS) module extracts multi-scale representations from low-frequency sub-bands, mitigating adverse effects induced by high-frequency components inherent to the low signal-to-noise ratio of ultrasound images. Meanwhile, the 2D Spectral Wavelet Dropout (SWD) strategy introduces frequency-selective regularization by randomly masking high-frequency detail sub-bands while retaining low-frequency structural information, thereby reducing the model's over-reliance on potentially noise-sensitive high-frequency responses during consistency training. Comprehensive evaluations across the BUS-BRA, TN3K, and CCAUI benchmarks demonstrate that our framework consistently outperforms existing semi-supervised approaches in both region overlap metrics and geometric contour accuracy. Visual comparisons confirm its robustness to scale variations, blurred boundaries and speckle interference. WMSR integrates low-frequency multi-scale enhancement and high-frequency spectral regularization into a frequency-aware paradigm, providing an effective method for semi-supervised ultrasound segmentation with sparse annotations.

## CRediT authorship contribution statement

**Xinwei Zhang:** Conceptualization, Methodology, Software, Investigation, Visualization, Writing – original draft. **Junyu Wu:** Formal analysis, Validation, Writing – original draft. **Chunyi Yue:** Writing – review & editing.

**Jax Luo:** Writing – review & editing. **Xiangyu Meng:** Writing – review & editing. **Guoping Xu:** Supervision, Project administration, Funding acquisition, Writing – review & editing.

## Declaration of competing interest

The authors declare that they have no known competing financial interests or personal relationships that could have appeared to influence the work reported in this paper.

## Funding

This work was supported by the Fundamental Research Funds for the Central Universities (JLU), the Guangdong Provincial Key Laboratory of Human Digital Twin (No. 2022B1212010004), and the Open Project Program of the State Key Laboratory of CAD&CG, Zhejiang University (No. A2322).

## Ethical approval

This study exclusively uses three publicly available, de-identified benchmark ultrasound datasets (BUS-BRA, TN3K, and CCAUI) released under open research access. No new human subjects were recruited and no private clinical data were collected; therefore, additional institutional ethical approval and informed consent were not required.

## Data and code availability

All ultrasound datasets analyzed in this study (BUS-BRA, TN3K, and CCAUI) are publicly available from their respective published repositories. The source code and configuration files of WMSR will be made publicly available at https://github.com/xwdevai/WMSR.

## Declaration of generative AI and AI-assisted technologies in the writing process

During the preparation of this work, the authors used AI-assisted language tools solely to improve readability and English language expression. After using these tools, the authors reviewed and edited the content as needed and take full responsibility for the content of the publication.